\pdfoutput=1

\documentclass{article}

\usepackage{microtype}
\usepackage{graphicx}
\usepackage{subcaption}
\usepackage{booktabs}
\usepackage{multirow}
\usepackage{hyperref}

\usepackage[preprint]{icml2027}

\usepackage{amsmath}
\usepackage{amssymb}
\usepackage{mathtools}
\usepackage{amsthm}
\usepackage{aliascnt}
\usepackage{array}
\usepackage{colortbl}
\usepackage{xcolor}
\usepackage{placeins}
\usepackage[capitalize,noabbrev]{cleveref}

\makeatletter
\renewcommand{\ICML@preprint}{\textit{Preprint.}}
\renewcommand{\printAffiliationsAndNotice}[1]{\global\icml@noticeprintedtrue%
  \stepcounter{@affiliationcounter}%
  {\let\thefootnote\relax\footnotetext{\hspace*{-\footnotesep}\ificmlshowauthors #1\fi%
      \forloop{@affilnum}{1}{\value{@affilnum} < \value{@affiliationcounter}}{%
        \textsuperscript{\arabic{@affilnum}}\ifcsname @affilname\the@affilnum\endcsname%
          \csname @affilname\the@affilnum\endcsname%
        \fi
      }.%
      { }Email: Chao Chen \textless{}cchao@buaa.edu.cn\textgreater{}.%
      \ifdefined\icmlcorrespondingauthor@text
         { }Correspondence to: \icmlcorrespondingauthor@text.%
      \fi\par\noindent
      Code: \url{https://github.com/cchao-jlu/M-CTF}.\par\noindent
      \Notice@String
    }%
  }%
}
\makeatother
\hypersetup{pdfsubject={Preprint}}

\theoremstyle{plain}
\newtheorem{theorem}{Theorem}[section]
\newaliascnt{proposition}{theorem}
\newtheorem{proposition}[proposition]{Proposition}
\aliascntresetthe{proposition}
\crefname{proposition}{Proposition}{Propositions}

\theoremstyle{definition}

\DeclareMathOperator{\spop}{sp}
\DeclareMathOperator{\clip}{clip}

\definecolor{oursrow}{HTML}{EBEEF4}


\renewcommand{\topfraction}{0.92}
\renewcommand{\bottomfraction}{0.88}

\renewcommand{\textfraction}{0.07}
\renewcommand{\floatpagefraction}{0.85}

\newcommand{\coltabpad}{%
  \setlength{\aboverulesep}{0.35ex}%
  \setlength{\belowrulesep}{0.45ex}%
  \setlength{\extrarowheight}{0.55pt}%
  \renewcommand{\arraystretch}{1.03}%
}

\icmltitlerunning{Beyond One-Sided Likelihoods: Multimodal Conditional Typicality Flows}

\begin{document}

\twocolumn[
  \icmltitle{Beyond One-Sided Likelihoods: Multimodal Conditional Typicality Flows\texorpdfstring{\\}{ }for Causal One-Class Audio-Visual Forensics}

  \icmlsetsymbol{equal}{*}

  \begin{icmlauthorlist}
    \icmlauthor{Chao Chen}{buaa}
    \icmlauthor{Yiqi Tong}{buaa}
    \icmlauthor{Qifeng Jia}{buaa}
    \icmlauthor{Zhongyi Li}{buaa}
    \icmlauthor{Yiming Zhu}{buaa}
    \icmlauthor{Fuzhen Zhuang}{buaa}
  \end{icmlauthorlist}
  \icmlaffiliation{buaa}{Beihang University, Beijing, China}
  \icmlcorrespondingauthor{Fuzhen Zhuang}{zhuangfuzhen@buaa.edu.cn}

  \icmlkeywords{Audio-Visual Forensics, One-Class Anomaly Detection, Normalizing Flows, Typicality Testing, Conformal Prediction, Sequential Testing}

  \vskip 0.3in
]

\printAffiliationsAndNotice{}

\begin{abstract}
One-class audio-visual forgery detectors typically treat low motion likelihood or weak
synchrony as evidence of synthesis, yet modern generators can invert both signals: weak
guidance gives synthetic lip motion higher likelihood than genuine speech, and joint
audio-video generation ranks above authentic recordings on pretrained synchrony tests.
We characterize when variance contraction reverses radial error rankings, prove
three-moment parameter identifiability in a stationary $\mathrm{AR}(1)$ model at matched
one-step energy, and center short-lag innovation autocovariances against each trajectory's
exact permutation mean to capture directional persistence missed by quadratic white-noise
tests. We introduce \textbf{Multimodal Conditional Typicality Flows}
(\textbf{\textsc{M-CTF}}), a causal real-only detector coupling three autoregressive
innovation flows with closed-form cross-modal Schur residuals, 2D framing localization,
and disjoint split-conformal calibration for finite-sample offline and finite-horizon
streaming false-alarm control. Across weak-guidance portrait diffusion and joint
audio-visual benchmarks under a shared outer calibration pool, \textsc{M-CTF} recovers
sensitivity where two-sided energy, portmanteau white-noise tests, and pretrained
synchrony detectors fail, more than doubling low-false-alarm recall over the strongest
one-class baseline while controlling streaming false alarms faster than real time. In a
timestamp-locked single-pass evaluation on unseen portrait and joint audio-video
generators, \textsc{M-CTF} improves low-false-alarm recall over both single-branch
specialists, and shuffling individual mouth innovations collapses discrimination whereas
short-block shuffling preserves it.
\end{abstract}

\section{Introduction}
\label{sec:intro}

\begin{figure}[t]
  \centering
  \centerline{\includegraphics[width=0.95\columnwidth]{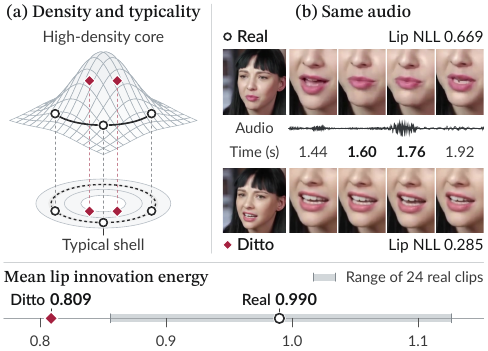}}
  \caption{\textbf{High likelihood can mask atypical lip motion.}\protect\newline
  \textbf{(a)} The typical shell surrounds the density peak (schematic).\protect\newline
  \textbf{(b)} At $1.60$ and $1.76\text{ s}$, only the real speaker's lips nearly close.\protect\newline
  Yet over $4\text{ s}$, \textsc{Ditto} ($w = 0.5$) has lower lip NLL and mean energy.}
  \label{fig:motivation}
\end{figure}

Modern audio-visual generators synthesize natural speech and facial motion \cite{hacohen2026ltx2,tu2025stableavatar,wang2025fantasytalking}. Detectors trained on known forgeries \cite{oorloff2024avff,chen2024demamba,kim2026xavdt} often latch onto generator-specific artifacts and degrade on new pipelines. \mbox{\emph{One-class}} detectors instead learn regularities of authentic video. Yet synthetic motion can appear more predictable, and synthetic sound more tightly aligned with video, than genuine recordings:
\begin{list}{}{\setlength{\leftmargin}{1.1em}\setlength{\rightmargin}{0.6em}\setlength{\topsep}{3.2pt}\setlength{\partopsep}{0pt}}
\item\itshape How can a causal detector fitted solely to authentic videos detect forgeries when likelihood and synchrony scores rank synthetic clips as more typical than real ones?
\end{list}

{\clubpenalty=10000\textbf{When Synthetic Videos Appear Too Consistent.} Authentic speech exhibits natural variability in facial dynamics and audio-visual coordination. Under weak classifier-free guidance (\textsc{CFG}) \cite{ho2022classifier}, repeated generations from the same prompt or portrait contract around a smoothed conditional trajectory. When this variance contraction outweighs squared mean drift, expected prediction-error energy drops below that of real speech, inverting one-sided outlier scores (\cref{fig:motivation}a) \cite{nalisnick2019deep,nalisnick2019typicality,wang2020further}. On \textsc{Ditto} \cite{li2025ditto}, raw lip-motion likelihood favors synthetic speech over genuine recordings (\cref{fig:motivation}b), while pretrained \textsc{AVAD} \cite{feng2023self} ranks jointly generated \textsc{LTX-2} \cite{hacohen2026ltx2} and \textsc{NativeAV} above authentic clips.\par}

{\clubpenalty=10000\textbf{Directional Temporal Order Beyond Energy.} Two-sided energy tests detect severe variance contraction, yet contraction and mean drift can cancel in marginal energy. Even at matched single-step energy, errors can persistently reinforce one another or alternate in sign. Classical portmanteau tests \cite{ljung1978measure} square lag correlations and discard this directional sign. Centering short-lag innovation inner products against each clip's exact permutation mean isolates directional local persistence: shuffling individual lip innovations erases the signal, whereas shuffling short contiguous blocks preserves it.\par}

{\clubpenalty=10000\textbf{De-Engineered Multimodal Typicality.} Clips with plausible lip timing can still violate cross-modal predictability between facial, scene, and acoustic representations. \textbf{Multimodal Conditional Typicality Flows} (\textsc{M-CTF}) couples three causal innovation flows with closed-form ridge-whitened cross-modal Schur residuals (\cref{fig:overview}), eliminating neural spline heads on cross-modal subspaces. At each $0.8\text{ s}$ checkpoint, 2D framing coordinates localize portrait and temporal ranks against similarly framed real videos \cite{guan2023localized,hore2025rlcp}, and a geometric face gate combines open-scene, portrait, and temporal Cauchy scores. Calibrating fused scores and maximum prefix excess on a parent-disjoint outer reference pool guarantees finite-sample false-alarm control offline and across finite streaming horizons. Our contributions are:\par}
\begin{itemize}\setlength{\itemsep}{1.5pt}\setlength{\parskip}{0pt}\setlength{\topsep}{2.5pt}
  \item \textbf{Ranking Inversion and Signed Temporal Identifiability \mbox{(\cref{sec:theory})}.}
  We characterize when seed-variance contraction reverses radial error rankings, prove in a stationary $\mathrm{AR}(1)$ model that three innovation moments uniquely identify variance, squared mean drift, and autocorrelation at matched one-step energy, and derive trajectory-conditional permutation-centered lag statistics that retain signed persistence lost by quadratic portmanteau tests.

  \item \textbf{De-Engineered Multimodal Typicality and Finite-Sample Control \mbox{(\cref{sec:method})}.}
  Replacing neural Schur splines with closed-form ridge-whitened cross-modal residuals cuts trainable parameters by $42\%$ while coupling three causal innovation flows through 2D framing localization and gated Cauchy pooling. Calibrating fused scores and maximum prefix excess on a parent-disjoint outer split guarantees finite-sample marginal false-alarm control offline and over finite streaming horizons.

  \item \textbf{Complementary Evidence and Timestamp-Locked Generalization \mbox{(\cref{sec:experiments})}.}
  Matched-formula ablations show complementary gains from temporal innovations on low-guidance portraits and cross-modal residuals on joint audio-visual suites. A timestamp-locked single-pass evaluation on unseen \textsc{FantasyTalking} and \textsc{JavisDiT} confirms matched-FPR branch complementarity, replicates short-range temporal order sensitivity out of sample, and separates score-ranking transfer from covariate-free cross-domain threshold shift.
\end{itemize}

\section{Related Work}
\label{sec:related}

\textbf{Supervised Classifiers and Generator Shift.} Spatiotemporal forgery classifiers \cite{haliassos2021lips,haliassos2022realforensics,yang2023avoiddf,shao2024dgm4,oorloff2024avff,chen2024demamba,kim2026xavdt} and spectral-residual detectors \cite{hidekel2026sonar} learn artifacts from labeled fakes, yet recent benchmarks \cite{cai2023lavdf,croitoru2025mavos,xiong2025thb,hu2026mvad,nie2026fovb,ma2026aigvdbench} and shift studies \cite{smeu2025avhalign,boldisor2026ssl,liu2026singing,fang2026real} show sharp drops and severe miscalibration on unseen diffusion architectures.

\textbf{One-Class Audio-Visual Detection.} Real-only methods score representation curvature or equivariance \cite{zheng2025d3,interno2025restrav,zhang2025nsgvd,alexis2026gepc}, unimodal manifolds \cite{zhao2026tight,wang2026breaking}, or cross-modal synchronization \cite{reiss2023factor,feng2023self,liang2024speechforensics,smeu2025avhalign}. Prior work links high-likelihood outliers to density geometry \cite{kirichenko2020why,kamkari2024geometric} or aggregates marginal flow statistics \cite{morningstar2021density}. We instead analyze what the temporal order of causal innovations reveals when marginal energy matches authentic video, and pair it with closed-form cross-modal residuals.

\textbf{Localized and Sequential Conformal Testing.} Conformal outlier tests calibrate anomaly scores on exchangeable reference data \cite{vovk2005algorithmic,bates2023testing,angelopoulos2023conformal,zhang2025cades}. Localized, weighted, and online extensions \cite{guan2023localized,barber2023conformal,correia2025otconformal,areces2025online,prinster2026cpc,hore2025rlcp} address covariate shift, while test martingales \cite{ramdas2023game,prinster2025watch,alami2026set,shaer2026cctm} monitor indefinite horizons. We combine 2D framing localization on an inner split with disjoint outer order-statistic calibration for exact finite-sample offline and finite-horizon streaming control.

\section{Why One-Sided Typicality Fails}
\label{sec:theory}

\subsection{Problem Setup}
\label{sec:setup_notation}

An audio-visual stream $X_{1:M}$ consists of $M$ chunks of $0.8\text{ s}$ ($M = 5$ for $4.0\text{ s}$ clips). At nominal level $\alpha \in (0,1)$, we test the authentic null $H_0 : X_{1:M} \sim P_0$ either offline at $M$ or sequentially across causal prefixes $X_{1:m}$ (abbreviated $x$), indexing checkpoints by $m$ and feature steps by $t$.

\subsection{Variance Contraction and Ranking Inversion}
\label{sec:thm_cfg}

Conditional generation perturbs prediction errors in two opposing ways: trajectories contract around their conditional mean while that mean drifts away from authentic dynamics. Let $\epsilon_t \in \mathbb{R}^d$ be a zero-mean whitened residual with unit per-coordinate energy under $P_0$. Under generator $Q_w$ at guidance scale $w \ge 0$, let $\mu_w$ denote the conditional residual mean across sampling seeds, $\sigma_w^2$ the per-coordinate seed variance around $\mu_w$, and $B_w$ the expected per-coordinate squared norm of $\mu_w$ (proofs in Appendix~\ref{app:proofs}).

\begin{proposition}[Variance Contraction and Radial Inversion]
  \label{prop:cfg_radial}
  Under the residual model above, the per-coordinate energy gap relative to $P_0$ decomposes as
  \begin{equation}
    \Delta\mathcal{E}(w) = \frac{1}{d}\mathbb{E}_{Q_w}\bigl[\|\epsilon_t\|^2\bigr] - 1 = \sigma_w^2 + B_w - 1.
    \label{eq:energy_decomp}
  \end{equation}
  If $\epsilon_t \sim \mathcal{N}(0, I_d)$ under $P_0$ versus fixed-mean $\mathcal{N}(\mu_w, \sigma_w^2 I_d)$ under $Q_w$, then for any strictly increasing radial score $h(\|\epsilon_t\|^2)$ with fixed $\Delta\mathcal{E}(w) < 0$, $\mathrm{AUROC}(h) \to 0$ as $d \to \infty$.
\end{proposition}

Whenever seed-variance contraction outweighs mean drift ($1 - \sigma_w^2 > B_w$), increasing radial scores invert below chance in high dimensions. Near $\Delta\mathcal{E}(w) = 0$, contraction and drift cancel in marginal radial energy, while normalizing-flow negative log-likelihood (NLL) adds a log-Jacobian volume term that also inverts empirically under weak guidance (\cref{sec:cfg_exp}).

\subsection{Short-Range Identifiability and Signed Lag Centering}
\label{sec:ar_moments}

Two trajectories can share identical single-step energy yet differ in whether consecutive errors reinforce or cancel one another. For second-order stationary innovations $u_t \in \mathbb{R}^d$ with per-coordinate lag-$k$ inner products $A_k = \tfrac{1}{d}\mathbb{E}[u_t^\top u_{t-k}]$ ($A_0 > 0$), three-step accumulation satisfies
\begin{equation}
  \mathrm{VR}_3 = \frac{\mathbb{E}\|u_t + u_{t-1} + u_{t-2}\|^2}{3d A_0} = 1 + \frac{4A_1 + 2A_2}{3A_0}.
  \label{eq:ar_moments}
\end{equation}
To test identifiability when marginal energy matches $P_0$, model unfiltered feature increments $Y_t \in \mathbb{R}^d$ as a stationary $\mathrm{AR}(1)$ process with mean $0$, covariance $I_d$, and lag-$1$ coefficient $\rho_0 \in (-1,1)$ under $P_0$, versus mean $\mu_w$, isotropic covariance $\sigma_w^2 I_d$ ($\sigma_w^2 > 0$), and coefficient $\rho_w \in (-1,1)$ under $Q_w$, filtered into authentic whitened innovations $u_t = (Y_t - \rho_0 Y_{t-1})/\sqrt{1-\rho_0^2}$.

\begin{proposition}[Temporal Moment Identification]
  \label{prop:ar_id}
  Under the stationary $\mathrm{AR}(1)$ model above, $(A_0, A_1, \mathrm{VR}_3) = (1, 0, 1)$ under $P_0$, and $(A_0, A_1, \mathrm{VR}_3)$ uniquely identify $(\sigma_w^2, B_w, \rho_w)$ under $Q_w$---including when single-step innovation energy matches authentic video ($A_0 = 1$).
\end{proposition}

Three-step accumulation separates persistent drift from correlated fluctuations even when $(A_0, A_1)$ coincide. Intuitively, a steady mean offset and a zero-mean trajectory with positive lag-$1$ persistence can share identical $(A_0, A_1)$, yet steady drift persists undiminished at lag $2$ whereas autoregressive fluctuations decay geometrically, separating $\mathrm{VR}_3$ (Appendix~\ref{app:proofs}). On finite clips of length $T$, classical portmanteau tests such as \textsc{Ljung--Box} \cite{ljung1978measure} square lag correlations, discarding the directional sign that distinguishes persistent drift from alternating cancellation. Given an observed sequence $u_{1:T}$ with mean coordinate energy $e > 0$ and sample lag-$k$ inner product $\hat{A}_k$ averaged over the $T - k$ lag-$k$ pairs, uniform time permutations $\pi \in \mathcal{S}_T$ assign equal probability to every ordered pair of distinct steps, yielding exact conditional expectation $c_\pi = \mathbb{E}_\pi[\hat{A}_k \mid u_{1:T}]$ and permutation-centered signed lag statistics
\begin{equation}
  c_\pi = \frac{\bigl\|\sum_{t=1}^T u_t\bigr\|^2 - \sum_{t=1}^T \|u_t\|^2}{dT(T-1)}, \quad
  D_k = \frac{\hat{A}_k - c_\pi}{e + \varepsilon},
  \label{eq:perm_dk}
\end{equation}
for $k \in \{1, 2\}$ with $\varepsilon = 10^{-8}$. Conditioning $c_\pi$ on $u_{1:T}$ isolates temporal order from radial shrinkage in $O(dT)$ time without Monte Carlo shuffling (\cref{sec:cfg_exp}).

\begin{figure*}[t]
  \centering
  \centerline{\includegraphics[width=0.98\textwidth]{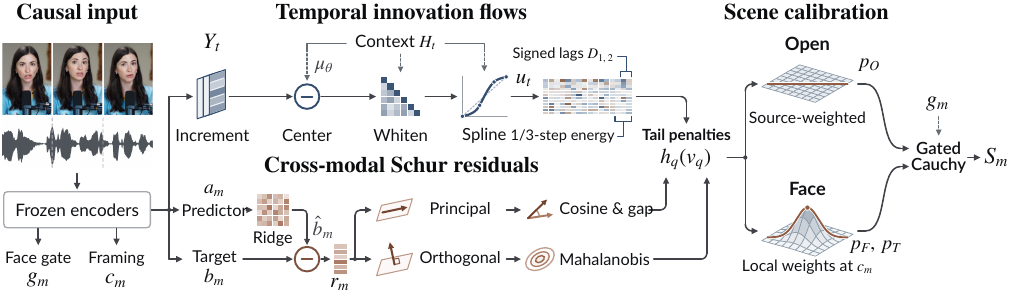}}
  \caption{\textbf{\textsc{M-CTF} causal scoring and scene-localized calibration at checkpoint $m$.} Frozen encoders extract causal visual, mouth, and audio features along with face gate $g_m$ and static 2D framing $c_m$. Three autoregressive innovation flows track short-range temporal dynamics ($u_t$, yielding signed lags $D_{1,2}$ and $1$-/$3$-step energies), while closed-form ridge regression extracts cross-modal Schur residuals $r_m$ scored via principal cosine/gap and orthogonal Mahalanobis energies without neural Schur splines. Parameter-free tail penalties $h_q(v_q)$ pool into source-weighted open rank $p_O$ and 2D-localized face ranks $(p_F, p_T)$, which combine through gated positive-part Cauchy fusion into $S_m$.}
  \label{fig:overview}
\end{figure*}

\section{Multimodal Conditional Typicality Flows}
\label{sec:method}

At each checkpoint $m$, \textsc{M-CTF} tests whether observed motion and sound remain predictable in the same way as authentic video (\cref{fig:overview}). Three causal innovation flows capture short-range temporal error dynamics, while closed-form cross-modal Schur residuals measure inter-modal predictability without neural spline heads on Schur subspaces. All parameters and thresholds are estimated on five parent-video-disjoint authentic splits: model fitting ($\mathcal{D}_{\mathrm{fit}}$), channel and subgroup rank standardization, inner localization ($\mathcal{D}_{\mathrm{in}}$), and outer split-conformal calibration ($\mathcal{D}_{\mathrm{out}}$; split sizes in Appendix~\ref{app:prelock}).

\subsection{Extracting Temporal and Closed-Form Schur Residuals}
\label{sec:dual_heads}

Frozen \textsc{DINOv2} \cite{oquab2024dinov2}, causal-buffered \textsc{WavLM} \cite{chen2022wavlm}, and windowed \textsc{CLAP} \cite{wu2023clap} encoders extract stabilized scene, $\mathrm{Sim}(2)$-aligned facial, and acoustic features from the observed prefix, with all PCA subspaces, flows, and ridge predictors fitted solely on $\mathcal{D}_{\mathrm{fit}}$.

\textbf{Temporal Innovation Flows.} Across open-scene visual, lip-kinematic, and face-to-audio views, let $Y_t \in \mathbb{R}^d$ denote the projected feature increment at step $t$ given causal context $H_t$ (past increments, cross-modal history, and geometric covariates). Each autoregressive flow applies context-predicted mean centering, inverse Cholesky whitening, and an elementwise rational-quadratic spline \cite{durkan2019neural}:
\begin{equation}
  u_t = T_\theta\!\Bigl(L_\theta(H_t)^{-1}\bigl(Y_t - \mu_\theta(H_t)\bigr);\, H_t\Bigr),
  \label{eq:innov_map}
\end{equation}
trained on $\mathcal{D}_{\mathrm{fit}}$ by exact NLL. From $u_{1:T}$, we compute normalized $1$- and $3$-step energies, permutation-centered signed lags $(D_1, D_2)$ in \cref{eq:perm_dk}, $3$-step log variance ratios \cite{lo1988stock}, and face-to-audio predictive deficits, paired with a prefix-causal $12.5\text{ Hz}$ lip-audio ridge cosine error (Appendix~\ref{app:impl}).

\textbf{Closed-Form Cross-Modal Schur Residuals.} Sequences with plausible lip timing can still violate cross-modal covariance structure. For centered prefix summaries $(a_m, b_m)$ with authentic covariances $\Sigma_{aa}, \Sigma_{ab}$ and ridge $\lambda > 0$, linear prediction leaves the residual
\begin{equation}
  r_m = b_m - \Sigma_{ab}^\top\bigl(\Sigma_{aa} + \lambda I\bigr)^{-1} a_m,
  \label{eq:schur_res}
\end{equation}
whose covariance approaches the Schur complement $\Sigma_{bb \mid a}$ as $\lambda \to 0$. Rather than fitting neural spline flows on Schur subspaces---whose log-Jacobians can invert under contraction---we score $r_m$ in closed form via ridge-whitened principal and orthogonal-complement log Mahalanobis energies, bidirectional prediction cosine errors, and conditional-minus-marginal log-energy reductions (Appendix~\ref{app:impl}).

\subsection{Tail Penalties and Three-Path Pooling}
\label{sec:tail_regime}

\textbf{Tail Scoring.} Each raw statistic $q$ is mapped via its empirical normal quantile on authentic validation data to a standardized coordinate $v_q \in \mathbb{R}$. Writing $\spop(v) = \log(1 + e^v)$ and $q_{3/4}$ for the standard normal upper quartile, we apply one of two parameter-free tail penalties:
\begin{equation}
  h_q(v_q) =
  \begin{cases}
    \spop(v_q), & \text{upper tail},\\
    \spop(|v_q| - q_{3/4}), & \text{two-sided}.
  \end{cases}
  \label{eq:tail_shapes}
\end{equation}
Upper tails score positive lag persistence $(D_1, D_2)$, $\log\mathrm{VR}_3$, predictive deficits, cosine errors, and cross-modal Schur energies, whereas two-sided penalties score visual innovation and pose-canceled kinematic energies to detect both drift and severe contraction.

\textbf{Three Evidence Paths.} The $30$ unique statistics are organized into three paths $b \in \{O, F, T\}$: \textbf{global open Schur} $O$ (visual, acoustic, and cross-modal families), \textbf{portrait Schur} $F$ (kinematic and cross-modal families, sharing six global cross-modal statistics with $O$), and \textbf{temporal dynamics} $T$ (innovation-moment and stepwise audio-visual families). Averaging penalties within each family $j$ and mapping each family mean via its authentic rank to a standard normal score $z_{b,j}(x)$ yields log-mean-exp path scores across the $J_b$ families:
\begin{equation}
  S_b(x) = \log\!\Bigl(\frac{1}{J_b}\sum_{j=1}^{J_b} \exp\bigl(z_{b,j}(x)\bigr)\Bigr), \quad b \in \{O, F, T\}.
  \label{eq:lse_regime}
\end{equation}
Averaging within each family stabilizes single-channel noise across correlated views, while normal-rank standardization prevents larger families from dominating smaller ones. The smooth maximum in \cref{eq:lse_regime} then preserves anomalies localized to a single mechanism---such as lip-lag persistence or cross-modal covariance mismatch---without dilution from quiescent families.

\subsection{Scene Localization and Gated Cauchy Calibration}
\label{sec:cal_method}

Studio portraits and wild-scene speech can share face area yet differ markedly in background motion. Each prefix carries a static 2D framing coordinate $c(x) \in \mathbb{R}^2$ combining log face-area scale with a scene-context projection (Appendix~\ref{app:impl}). On the inner reference split $\mathcal{D}_{\mathrm{in}}$, $S_O(x)$ maps to a source-weighted global rank $p_O(x)$, while portrait paths $b \in \{F, T\}$ compare against $n$ face references $\{(c_i, S_{b,i})\}_{i=1}^n \subset \mathcal{D}_{\mathrm{in}}$ using adaptive Gaussian kernel weights $\omega_i(c)$ with total local weight $W(c) = \sum_{i=1}^n \omega_i(c)$:
\begin{equation}
  p_b(x) = \frac{1 + \sum_{i=1}^n \omega_i(c)\,\mathbb{I}\{S_{b,i} \ge S_b(x)\}}{1 + W(c)}, \quad b \in \{F, T\}.
  \label{eq:p_loc}
\end{equation}
Letting $\omega_{\max} = \max(1, \max_i \omega_i(c))$ and $\Omega = \omega_{\max} + W(c)$, localized ranks satisfy:

\begin{proposition}[Localized Multi-Source Validity]
  \label{prop:loc2d}
  Under $P_0$, conditional on framing covariates $C$ with test coordinate $c$, suppose reference and test scores on path $b \in \{F, T\}$ are conditionally independent with laws $P_1, \dots, P_n, P_c$. Then
  \begin{equation}
    \begin{aligned}
      \mathbb{P}_{P_0}\bigl(p_b(X_{n+1}) \le \alpha \mid C\bigr) &\le \alpha + \frac{(1-\alpha)(\omega_{\max} - 1)}{\Omega} \\
      &\quad + \frac{2}{\Omega}\sum_{i=1}^n \omega_i(c)\,d_{\mathrm{TV}}(P_i, P_c).
    \end{aligned}
    \label{eq:loc_valid}
  \end{equation}
\end{proposition}

Matching both face scale and scene context targets the local discrepancy term $d_{\mathrm{TV}}(P_i, P_c)$ relative to scale-only matching, while subsequent calibration on the disjoint outer split $\mathcal{D}_{\mathrm{out}}$ guarantees exact marginal validity regardless of inner kernel bandwidth approximation.

\textbf{Gated Cauchy Fusion and Outer Cutoff.} To combine upper-tail evidence across $(p_O, p_F, p_T)$ without letting routine median ranks dilute an active branch, we apply the positive-part Cauchy map $H(p) = \cot(\pi p)\,\mathbb{I}\{p < 1/2\}$ and weight portrait paths by a motion-free geometric face gate $g(x) \in [0, 1]$:
\begin{equation}
  S(x) = \frac{H(p_O(x)) + g(x)\bigl(H(p_F(x)) + H(p_T(x))\bigr)}{1 + 2g(x)}.
  \label{eq:unified_score}
\end{equation}
When no face is visible ($g(x) = 0$), $S(x)$ reduces to $H(p_O(x))$; when $g(x) > 0$, finite local weight enforces $p_b(x) \ge (1 + W(c))^{-1}$, placing a finite ceiling on any isolated portrait branch. Finally, setting $\hat{\tau}_\alpha$ to the $\lceil(1-\alpha)(n_{\mathrm{out}}+1)\rceil$-th smallest score on the disjoint outer split $\mathcal{D}_{\mathrm{out}}$ of size $n_{\mathrm{out}}$ and rejecting $H_0$ offline when $S(X_{1:M}) > \hat{\tau}_\alpha$ guarantees $\mathbb{P}_{P_0}(S(X_{1:M}) > \hat{\tau}_\alpha) \le \alpha$ under exchangeability.

\subsection{Finite-Horizon Streaming Detection}
\label{sec:guarantees}

Repeatedly applying an offline cutoff across $M$ causal prefixes inflates family-wise false alarms, whereas a single raw trajectory-maximum cutoff (\textbf{Global Order}) under-triggers on portraits because open-scene maxima have heavier tails. Subtracting a gate-interpolated inner scene baseline $\tau_{\mathrm{base}}(g_m)$ from each prefix score $S_m = S(X_{1:m})$, \textbf{Excess Order} calibrates the trajectory maximum excess on $\mathcal{D}_{\mathrm{out}}$:
\begin{equation}
  E(X) = \max_{1 \le m \le M}\bigl(S_m - \tau_{\mathrm{base}}(g_m)\bigr).
  \label{eq:excess_stat}
\end{equation}
Setting $\hat{\delta}_M$ to the outer $(1-\alpha)$ conformal order statistic of $E$ on $\mathcal{D}_{\mathrm{out}}$ triggers an alarm at the first checkpoint $\hat{m}(X)$ where $S_m > \tau_{\mathrm{base}}(g_m) + \hat{\delta}_M$, reducing sequential multiple testing across $M$ dependent prefixes to a single exchangeable scalar comparison.

\begin{theorem}[Finite-Horizon Sequential Validity]
  \label{thm:streaming}
  Fix prefix-consistent scores $S_m$ and scene baseline $\tau_{\mathrm{base}}$ prior to outer calibration on $\mathcal{D}_{\mathrm{out}}$. If $(X, \mathcal{D}_{\mathrm{out}})$ are exchangeable under $P_0$ conditional on all inner splits, the causal stopping time $\hat{m}(X)$ satisfies $\mathbb{P}_{P_0}(\hat{m}(X) \le M) = \mathbb{P}_{P_0}(E(X) > \hat{\delta}_M) \le \alpha$ for all $\alpha \in (0,1)$.
\end{theorem}

\section{Experiments}
\label{sec:experiments}

\begin{table*}[t]
  \caption{\textbf{Cross-benchmark detection under a shared disjoint outer calibration pool}
  ($\mathcal{D}_{\mathrm{out}}$, $596$ authentic clips, $k^*{=}568$ at $\alpha{=}0.05$;
  six-suite breakdown in \cref{tab:app_blind_full}; \textsc{ReStraV-OC21D} fitted on all
  $22{,}480$ $\mathcal{D}_{\mathrm{fit}}$ clips): per-suite and mean AUROC (\textbf{Avg.-4}),
  mean recall at $5\%$ empirical suite FPR (\textbf{4-E@5}), frozen recall (\textbf{4-TPR}),
  and worst-suite FPR across six suites (\textbf{Max-6}, $\downarrow$). $^*$Supervised at
  default $0.5$ (\textnormal{Def.}) and $\mathcal{D}_{\mathrm{out}}$ (\textnormal{Cal.})
  cutoffs (\textbf{bold}/\underline{underlined}: 1st/2nd one-class).}
  \label{tab:main_blind}
  \centering
  \footnotesize
  \setlength{\tabcolsep}{2.2pt}\coltabpad
  \begin{tabular}{@{}l cccc @{\hspace{4pt}} cc @{\hspace{4pt}} cc@{}}
    \toprule
    \multirow{2}{*}{Method (Shared $\mathcal{D}_{\mathrm{out}}$ Calibration)} & \multicolumn{4}{c}{Generative Evaluation AUROC (\%) ($\uparrow$)} & \multicolumn{2}{c}{Ranking Summary ($\uparrow$)} & \multicolumn{2}{c}{Frozen ($\alpha{=}0.05$)} \\
    \cmidrule(lr){2-5}\cmidrule(lr){6-7}\cmidrule(lr){8-9}
    & THB & LTX-2 & NativeAV & OpenT2AV & \textbf{Avg.-4} & \textbf{4-E@5} & 4-TPR ($\uparrow$) & Max-6 ($\downarrow$) \\
    \midrule
    DeMamba* (Def.\ $0.5$) \cite{chen2024demamba} & $67.64$ & $63.39$ & $79.16$ & $75.89$ & $71.52$ & $18.42$ & $82.42$ & $97.00$ \\
    DeMamba* (Cal.\ $\mathcal{D}_{\mathrm{out}}$) \cite{chen2024demamba} & $67.64$ & $63.39$ & $79.16$ & $75.89$ & $71.52$ & $18.42$ & $22.50$ & $25.67$ \\
    Open-AVFF* (Cal.\ $\mathcal{D}_{\mathrm{out}}$) \cite{oorloff2024avff} & $48.62$ & $55.36$ & $55.38$ & $42.13$ & $50.37$ & $4.92$ & $5.42$ & $14.33$ \\
    \midrule
    AVAD (1-Sided Strict) \cite{feng2023self} & $42.85$ & $33.14$ & $23.40$ & $31.09$ & $32.62$ & $2.00$ & $6.33$ & $24.00$ \\
    AVAD (2-Sided Folded) \cite{feng2023self} & $42.76$ & $34.61$ & $30.38$ & $26.20$ & $33.49$ & $2.00$ & $6.33$ & $24.00$ \\
    D3 (CLIP-B/16) \cite{zheng2025d3} & $46.60$ & $\underline{67.19}$ & $61.36$ & $54.34$ & $57.37$ & $11.58$ & $\underline{9.75}$ & $9.33$ \\
    D3 (DINOv2-L) \cite{zheng2025d3} & $57.24$ & $62.00$ & $61.84$ & $55.32$ & $59.10$ & $13.00$ & $5.75$ & $12.00$ \\
    ReStraV-OC21D \cite{interno2025restrav} & $62.87$ & $42.92$ & $48.86$ & $\underline{56.35}$ & $52.75$ & $9.00$ & $1.58$ & $\underline{3.00}$ \\
    ReStraV-TFCurv \cite{interno2025restrav} & $\underline{76.94}$ & $61.06$ & $\underline{66.38}$ & $54.34$ & $\underline{64.68}$ & $\underline{15.33}$ & $5.58$ & $23.67$ \\
    \rowcolor{oursrow}\textbf{M-CTF (Ours)} & $\mathbf{87.15}$ & $\mathbf{67.86}$ & $\mathbf{78.55}$ & $\mathbf{71.87}$ & $\mathbf{76.36}$ & $\mathbf{38.92}$ & $\mathbf{19.08}$ & $\mathbf{2.00}$ \\
    \bottomrule
  \end{tabular}
\end{table*}

\begin{figure*}[t]
  \centering
  \centerline{\includegraphics[width=0.94\textwidth]{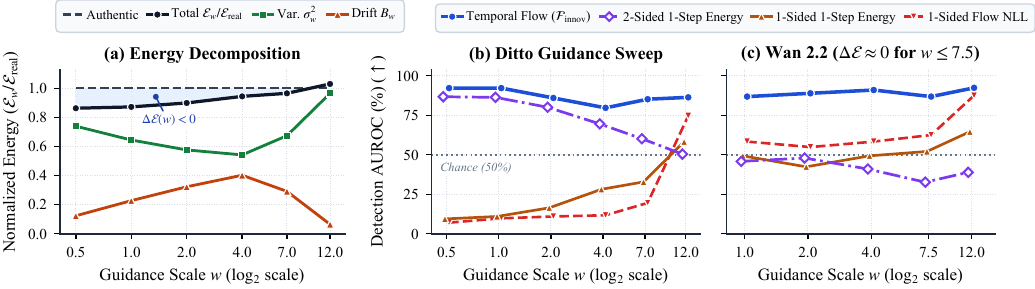}}
  \caption{\textbf{Variance contraction and multi-step temporal identifiability.} \textbf{(a)} On \textsc{Ditto} ($8$ speakers, $32$ clips/scale, $d{=}48$ lip flow), seed-variance contraction $1-\sigma_w^2$ exceeds drift $B_w$ through $w{=}7$ ($\Delta\mathcal{E}(w) < 0$) and reverses above $w{=}12$. \textbf{(b)} One-sided energy and NLL invert under weak guidance; two-sided $1$-step energy recovers contraction yet drops to chance at $w{=}12$, whereas multi-step scoring ($\mathcal{F}_{\mathrm{innov}}$) holds across scales. \textbf{(c)} On \textsc{Wan~2.2} ($6$ clusters, $24$ clips/scale, $\Delta\mathcal{E} \approx 0$ for $w \le 7.5$), two-sided $1$-step energy stays below chance while $\mathcal{F}_{\mathrm{innov}}$ exceeds $86\%$ AUROC.}
  \label{fig:cfg_mech}
\end{figure*}

\subsection{Experimental Setup}
\label{sec:exp_setup}

All representation encoders remain frozen, and every flow head, ridge predictor, localization bank, and conformal cutoff is fitted exclusively on authentic video splits disjoint at the parent-video level: training $\mathcal{D}_{\mathrm{fit}}$ ($22{,}480$ clips across six corpora), validation $\mathcal{D}_{\mathrm{val}}$ ($1{,}461$), standardization $\mathcal{D}_{\mathrm{std}}$ ($1{,}472$), inner localization $\mathcal{D}_{\mathrm{in}}$ ($798$), and outer calibration $\mathcal{D}_{\mathrm{out}}$ ($596$). Every one-class baseline, calibrated supervised detector, and \textsc{M-CTF} variant shares the exact same outer pool $\mathcal{D}_{\mathrm{out}}$ at nominal level $\alpha=0.05$ (with portrait-only \textsc{AVH-Align} \cite{smeu2025avhalign} calibrated on its $259$ valid-mouth clips). Evaluation covers four generative suites---\textsc{TalkingHeadBench} (\textsc{THB}) \cite{xiong2025thb}, \textsc{LTX-2} \cite{hacohen2026ltx2}, \textsc{NativeAV}, and \textsc{OpenT2AV}---plus \textsc{Hallo3} \cite{cui2025hallo3} and \textsc{DFDC} \cite{dolhansky2020dfdc} scope benchmarks, multi-seed \textsc{Ditto} \cite{li2025ditto}, \textsc{Wan~2.2} \cite{wan2025open}, and \textsc{Sonic} \cite{ji2025sonic} guidance sweeps, $540$-source low-guidance \textsc{StableAvatar} \cite{tu2025stableavatar} on \textsc{First Impressions V2} \cite{poncelopez2016chalearn}, unseen \textsc{VoxCeleb2} \cite{chung2018voxceleb2}, \textsc{OpenHumanVid} \cite{li2025openhumanvid}, and $999$ independent authentic streams, plus a timestamp-locked single-pass test on unseen \textsc{FantasyTalking} \cite{wang2025fantasytalking} and \textsc{JavisDiT} \cite{liu2025javisdit} (Appendix~\ref{app:prelock}). We report \mbox{AUROC}, recall at five-percent empirical suite FPR (\textbf{E@5}), and frozen $\mathcal{D}_{\mathrm{out}}$ \mbox{TPR}/\mbox{FPR}, with $10{,}000$-draw cluster-paired bootstrap intervals.

\subsection{Cross-Benchmark Evaluation}
\label{sec:main_results}

Across the four generative benchmarks under shared outer calibration (\cref{tab:main_blind}), \textsc{M-CTF} leads all one-class and supervised baselines with $76.4\%$ mean \mbox{AUROC} and $38.9\%$ low-false-alarm recall \textbf{4-E@5}, more than doubling the strongest one-class baseline in low-FPR recall while holding worst-suite false alarms across all six suites to $2.0\%$. Its largest gains over representation-curvature and static-frame baselines arise on audio-driven portraits and jointly generated scenes, whereas localized face swaps in \textsc{DFDC} and annealed portrait schedules in \textsc{Hallo3} remain near chance across global one-class methods (\cref{tab:app_blind_full}). Pretrained synchrony scoring with \textsc{AVAD} falls well below chance on every generative suite---even after two-sided rank folding---indicating that modern generators match or exaggerate the coarse alignment cues rewarded by contrastive synchrony models. Supervised classifiers \textsc{DeMamba} and \textsc{Open-AVFF} trigger severe false alarms at default cutoffs and lose most recall once recalibrated on $\mathcal{D}_{\mathrm{out}}$, as threshold shifting cannot repair cross-generator ranking collapse.

\subsection{Likelihood Inversion and Short-Range Temporal Order}
\label{sec:cfg_exp}

\begin{table}[t]
  \caption{\textbf{Likelihood inversion and signed short-lag temporal order} on the fixed
  $d{=}48$ lip innovation flow. \textbf{(a)} Mean gap vs.\ authentic clips and AUROC (\%)
  for radial energy $\tfrac{1}{2}\overline{u^2}$, negative log-Jacobian $J^-$, 1-sided NLL
  ($\mathrm{AUROC}({-}\mathrm{NLL}) = 100 - \mathrm{AUROC}(\mathrm{NLL})$), and 2-sided
  folded NLL (2S). \textbf{(b)} Fixed-head progression on $540$-source low-guidance
  \textsc{StableAvatar} ($w{=}2$, $1{,}080$ fakes).}
  \label{tab:cfg_mech}
  \centering
  \footnotesize
  \textbf{(a) Lip-Flow NLL Decomposition ($\mathrm{NLL} = c + \tfrac{1}{2}\overline{u^2} + J^-$)}\\[2pt]
  \setlength{\tabcolsep}{2.4pt}\coltabpad
  \begin{tabular}{@{}l cc ccc c@{}}
    \toprule
    Setting & $\Delta(\tfrac{1}{2}\overline{u^2})$ & $\Delta J^-$ & $\overline{u^2}$ & $J^-$ & NLL & 2S \\
    \midrule
    Ditto, $w{=}0.5$ & $-0.07$ & $-0.33$ & $9.38$ & $6.64$ & $7.03$ & $\mathbf{93.16}$ \\
    Ditto, $w{=}12$ & $+0.02$ & $+0.16$ & $58.20$ & $75.39$ & $\mathbf{74.61}$ & $71.68$ \\
    StabAv, $w{=}2$ & $-0.02$ & $-0.02$ & $36.82$ & $44.66$ & $42.14$ & $46.06$ \\
    \bottomrule
  \end{tabular}\\[3pt]
  \textbf{(b) Fixed Lip-Flow Statistics on StableAvatar ($w{=}2$)}\\[2pt]
  \setlength{\tabcolsep}{1.55pt}\coltabpad
  \begin{tabular}{@{}l cc@{}}
    \toprule
    Fixed Lip-Flow Statistic (2D-Loc.) & AUROC & E@5 \\
    \midrule
    Two-sided folded lip NLL & $46.06$ & $2.96$ \\
    Two-sided $1$-step energy ($E_1$) & $48.03$ & $2.69$ \\
    \textsc{Ljung--Box}($2$) (1S / 2S) & $42.69/49.44$ & $2.04/5.19$ \\
    Perm.-centered quadratic ($2$-sided) & $47.03$ & $3.89$ \\
    Multi-step ($E_1, L_1, E_3, \mathrm{VR}_3$) & $61.95$ & $6.48$ \\
    Uncentered signed lags $(\hat{A}_1, \hat{A}_2)$ & $67.32$ & $\mathbf{13.33}$ \\
    Perm.-centered signed lag-$1$ ($D_1$) & $64.09$ & $12.50$ \\
    \rowcolor{oursrow}\textbf{Perm.-centered signed $(D_1, D_2)$} & $\mathbf{67.97}$ & $\underline{13.06}$ \\
    \bottomrule
  \end{tabular}
\end{table}

\textbf{Variance Contraction and Radial Inversion.}
Sweeping classifier-free guidance on \textsc{Ditto} reveals why raw flow likelihoods invert (\cref{fig:cfg_mech}, \cref{tab:cfg_mech}a): under weak guidance, seed variance contracts faster than mean drift grows, pushing both radial innovation energy and the negative log-Jacobian below authentic speech and driving one-sided lip NLL down to $7.0\%$ \mbox{AUROC}. Raising guidance reverses the sign of both gaps, so simply negating NLL collapses well below chance at high guidance whenever the generation regime is unknown.

\textbf{Signed Lag Persistence vs.\ Portmanteau Tests.}
Two-sided folding of lip NLL or one-step energy recovers strong contraction on \textsc{Ditto} yet hovers below chance on near-matched-energy \textsc{StableAvatar} (\cref{tab:cfg_mech}b) and \textsc{Wan~2.2} (\cref{fig:cfg_mech}c). Classical \textsc{Ljung--Box} white-noise testing and quadratic lag traces fare no better because squaring lag correlations discards whether consecutive errors reinforce or cancel. Retaining the sign of normalized short-lag inner products recovers this directional persistence, and centering against each trajectory's exact permutation mean (\cref{eq:perm_dk}) supplies a zero-mean random-order baseline without Monte Carlo shuffling, lifting fixed-head \mbox{AUROC} from $48.0\%$ to $68.0\%$ ($+0.65$ points over uncentered signed lags; Appendix~\ref{app:mech}).

\subsection{Branch Complementarity and Closed-Form Schur}
\label{sec:ablations}

\textbf{Matched-Formula Branch Deletion.}
Holding the gated Cauchy mapping and outer $\mathcal{D}_{\mathrm{out}}$ calibration fixed (\cref{tab:ablation_v5}), deleting the temporal path collapses low-guidance \textsc{StableAvatar} toward chance, whereas deleting portrait cross-modal residuals costs $7.0$ \mbox{AUROC} points across the four generative suites. Lowering audio guidance from $w{=}5$ to $w{=}2$ on $60$ identity- and noise-matched \textsc{StableAvatar} sources further lifts \textsc{M-CTF} by $7.6$ points as temporal contraction strengthens (Appendix~\ref{app:mech}). Because portrait framing appears in both cross-modal \textsc{THB} avatars and contraction-dominated \textsc{StableAvatar} diffusion, hard routing by face gate $g$ cannot substitute for combining all three paths under one unified cutoff.

\begin{table}[t]
  \caption{\textbf{Branch complementarity, closed-form Schur simplification, and framing
  localization} under identical $\mathcal{D}_{\mathrm{out}}$ calibration ($596$ clips,
  $\alpha{=}0.05$): four-suite AUROC and \textbf{4-E@5}, $540$-source low-$w$
  \textsc{StableAvatar} AUROC and \textbf{E@5}, max FPR across six suites (\textbf{Mx6}),
  and wild-scene face FPR (\textbf{Wild}).}
  \label{tab:ablation_v5}
  \centering
  \footnotesize
  \setlength{\tabcolsep}{1.45pt}\coltabpad
  \begin{tabular}{@{}l cc cc cc@{}}
    \toprule
    \multirow{2}{*}{Detector Variant} & \multicolumn{2}{c}{Four Suites} & \multicolumn{2}{c}{Low-$w$ StabAv.} & \multicolumn{2}{c}{FPR ($\downarrow$)} \\
    \cmidrule(lr){2-3}\cmidrule(lr){4-5}\cmidrule(lr){6-7}
    & AUC & E@5 & AUC & E@5 & Mx6 & Wild \\
    \midrule
    $-$Temporal ($O{+}F$) & $\mathbf{78.94}$ & $\mathbf{44.00}$ & $52.57$ & $6.02$ & $2.00$ & $1.97$ \\
    $-$Portrait ($O{+}T$) & $69.34$ & $31.17$ & $\mathbf{71.04}$ & $\mathbf{18.33}$ & $\mathbf{1.67}$ & $0.99$ \\
    \midrule
    24-Flow Spline Schur & $75.16$ & $28.25$ & $59.38$ & $9.26$ & $6.33$ & $\mathbf{0.49}$ \\
    1D Scale ($\lambda_{\mathrm{ctx}}{=}0$) & $\underline{77.69}$ & $37.33$ & $\underline{67.21}$ & $\underline{14.17}$ & $3.33$ & $8.87$ \\
    \rowcolor{oursrow}\textbf{M-CTF (Ours)} & $76.36$ & $\underline{38.92}$ & $66.46$ & $12.59$ & $\underline{2.00}$ & $\underline{0.99}$ \\
    \bottomrule
  \end{tabular}
\end{table}

\textbf{Closed-Form Schur and 2D Framing.}
Replacing all twenty neural spline Schur heads with closed-form ridge-whitened energies eliminates over two-fifths of trainable parameters while substantially improving four-suite \textbf{4-E@5} and low-guidance portrait ranking under the same calibration budget (\cref{tab:ablation_v5}), showing that cross-modal subspace deviations are better captured by ridge-whitened quadratic residuals than by volume-sensitive spline heads. Compressing the statistic bank further to a $19$-statistic core or dropping the stepwise lip-audio cosine cue preserves complementary detection across both regimes (Appendix~\ref{app:impl}). Dropping visual scene context at $\lambda_{\mathrm{ctx}}{=}0$ inflates false alarms on wild-scene faces nearly ninefold ($0.99\%$ to $8.87\%$), consistent with \cref{prop:loc2d}.

\begin{table*}[t]
  \caption{\textbf{Timestamp-locked single-pass evaluation on unseen generators}
  ($200$ authentic and $200$ synthetic clips/panel; frozen $\mathcal{D}_{\mathrm{out}}$
  cutoff at $\alpha{=}0.05$, \textsc{AVH-Align} on $259$ valid-mouth $\mathcal{D}_{\mathrm{out}}$
  portraits; $^*$supervised $\mathcal{D}_{\mathrm{out}}$-calibrated; full table in
  \cref{tab:app_unseen_full}). \textbf{(a)} AUROC, \textbf{E@5}, and frozen TPR/FPR (\%) on
  \textsc{FantasyTalking} ($w{=}3, 5$) and \textsc{JavisDiT} ($240\text{p}$ \texttt{T2AV} +
  \textsc{AVE}; \textbf{bold}/\underline{underlined}: 1st/2nd one-class in AUROC and
  \textbf{E@5}). \textbf{(b)} $20$-seed mouth-innovation permutation drop
  $\Delta_{\mathrm{order}}$ ($[95\%\text{ CI}]$) on \textsc{FantasyTalking} ($w{=}3$).}
  \label{tab:unseen_blind}
  \centering
  \footnotesize
  \textbf{(a) Zero-Contact Score Ranking and Frozen-Cutoff Transfer Across Unseen Regimes}\\[1.5pt]
  \setlength{\tabcolsep}{1.45pt}\coltabpad
  \begin{tabular}{@{}l ccc @{\hspace{3.5pt}} ccc @{\hspace{3.5pt}} ccc@{}}
    \toprule
    \multirow{2}{*}{Method (Shared $\mathcal{D}_{\mathrm{out}}$)} & \multicolumn{3}{c}{FantasyTalking ($w{=}3$, Weak)} & \multicolumn{3}{c}{FantasyTalking ($w{=}5$, Def.)} & \multicolumn{3}{c}{JavisDiT ($240\text{p}$ \texttt{T2AV})} \\
    \cmidrule(lr){2-4}\cmidrule(lr){5-7}\cmidrule(lr){8-10}
    & AUROC & E@5 & TPR/FPR & AUROC & E@5 & TPR/FPR & AUROC & E@5 & TPR/FPR \\
    \midrule
    DeMamba* \cite{chen2024demamba} & $59.29$ & $9.00$ & $32.5/21.5$ & $60.37$ & $10.00$ & $30.0/21.5$ & $87.56$ & $43.00$ & $21.5/1.5$ \\
    Open-AVFF* \cite{oorloff2024avff} & $51.67$ & $6.50$ & $5.0/3.5$ & $53.24$ & $6.50$ & $5.0/3.5$ & $57.44$ & $13.00$ & $11.0/2.0$ \\
    \midrule
    AVAD (1-Sided) \cite{feng2023self} & $43.63$ & $1.00$ & $8.5/18.5$ & $42.24$ & $0.00$ & $7.5/18.5$ & $53.09$ & $\underline{8.50}$ & $0.5/0.0$ \\
    AVH-Align (1-Sided) \cite{smeu2025avhalign} & $64.78$ & $9.00$ & $14.0/9.0$ & $66.89$ & $10.00$ & $14.0/9.0$ & \multicolumn{3}{c}{--- \textit{(portrait mouth-ROI only)} ---} \\
    D3 (CLIP-B/16) \cite{zheng2025d3} & $65.56$ & $\underline{14.00}$ & $5.5/1.5$ & $\mathbf{70.92}$ & $\mathbf{21.00}$ & $7.5/1.5$ & $50.90$ & $0.50$ & $12.5/12.0$ \\
    D3 (DINOv2-L) \cite{zheng2025d3} & $62.96$ & $\mathbf{16.00}$ & $1.5/0.0$ & $63.45$ & $\underline{17.00}$ & $2.5/0.0$ & $40.39$ & $0.00$ & $0.5/11.5$ \\
    ReStraV-OC21D \cite{interno2025restrav} & $56.45$ & $4.50$ & $1.0/0.0$ & $53.95$ & $3.50$ & $0.5/0.0$ & $47.22$ & $0.00$ & $0.0/1.5$ \\
    ReStraV-TFCurv \cite{interno2025restrav} & $27.21$ & $2.00$ & $0.0/0.0$ & $39.64$ & $5.00$ & $0.0/0.0$ & $\mathbf{73.80}$ & $7.50$ & $7.5/7.0$ \\
    \midrule
    Spatial Specialist (Ours) & $59.76$ & $10.50$ & $3.0/2.0$ & $60.91$ & $9.00$ & $3.5/2.0$ & $\underline{63.09}$ & $7.00$ & $29.0/14.0$ \\
    Temporal Specialist (Ours) & $\mathbf{69.33}$ & $9.50$ & $9.0/5.0$ & $\underline{68.84}$ & $7.50$ & $7.0/5.0$ & $59.98$ & $7.00$ & $26.0/13.5$ \\
    \rowcolor{oursrow}\textbf{M-CTF (Ours)} & $\underline{66.34}$ & $\underline{14.00}$ & $1.5/0.5$ & $66.23$ & $9.50$ & $1.0/0.5$ & $62.78$ & $\mathbf{9.00}$ & $28.0/14.5$ \\
    \bottomrule
  \end{tabular}\\[2.5pt]
  \textbf{(b) Out-of-Sample $20$-Seed Synchronous Mouth-Innovation Permutation on FantasyTalking ($w{=}3$)}\\[1.5pt]
  \setlength{\tabcolsep}{2.7pt}\coltabpad
  \begin{tabular}{@{}l ccc cc@{}}
    \toprule
    Detector & Unpermuted & Token Shuffle & $\Delta_{\mathrm{order}}$ (Token) $[95\%\text{ CI}]$ & $7$-Step Block & $\Delta_{\mathrm{order}}$ (Block-$7$) $[95\%\text{ CI}]$ \\
    \midrule
    Standalone Lip Flow ($4$-Stat) & $77.52$ & $53.83$ & $\mathbf{+23.69}\;[+19.50, +27.79]$ & $77.28$ & $+0.24\;[-1.15, +1.72]$ \\
    Temporal Specialist (Ours) & $69.33$ & $50.95$ & $\mathbf{+18.38}\;[+15.03, +21.81]$ & $68.56$ & $+0.78\;[-0.28, +1.88]$ \\
    \rowcolor{oursrow}\textbf{M-CTF (Ours)} & $66.34$ & $56.49$ & $\mathbf{+9.85}\;[+7.23, +12.50]$ & $65.91$ & $+0.43\;[-0.60, +1.45]$ \\
    \bottomrule
  \end{tabular}
\end{table*}

\subsection{Timestamp-Locked Unseen Generators and Scope}
\label{sec:unseen_blind}

\textbf{Zero-Contact Ranking and Temporal Replication.}
To evaluate generalization without post-hoc model or channel selection, we locked all weights, reference pools, and $\mathcal{D}_{\mathrm{out}}$ thresholds via RFC-3161 timestamps before generating and scoring two unseen pipelines in a single isolated pass (\cref{tab:unseen_blind}, Appendix~\ref{app:unseen_blind}): $14$B audio-driven portrait diffusion \textsc{FantasyTalking} \cite{wang2025fantasytalking} at weak $w{=}3$ and default $w{=}5$ guidance, and joint audio-video diffusion \textsc{JavisDiT} \cite{liu2025javisdit} paired with \textsc{AVE} \cite{tian2018ave}. \textsc{M-CTF} transfers positive discrimination to both unseen domains---exceeding every external baseline in weak-guidance portrait \mbox{AUROC}---and attains higher \textbf{E@5} than either single-branch specialist across all three panels, whereas frame-level \textsc{D3} variants that are competitive on portraits drop near or below chance on joint audio-video generation. Under synchronous $20$-seed permutations on \textsc{FantasyTalking} (\cref{tab:unseen_blind}b), shuffling individual mouth innovations causes a sharp \mbox{AUROC} drop of $23.7$ points on the standalone lip flow and $9.9$ points in full \textsc{M-CTF}, whereas $7$-step block shuffling leaves all three detectors virtually unchanged, replicating short-range temporal order sensitivity out of sample.

\textbf{Matched-FPR Complementarity vs.\ Covariate-Free Cutoffs.}
Comparing detectors at matched \textbf{E@5} ($10$ false alarms each on $w{=}3$ \textsc{FantasyTalking}) shows active branch complementarity: \textsc{M-CTF} retains $17$ of the temporal specialist's $19$ detections and adds $11$ new hits, raising detections from $19$ to $28$. Under the frozen $\mathcal{D}_{\mathrm{out}}$ cutoff, however, finite local portrait weight caps isolated portrait Cauchy terms (\cref{sec:cal_method}), making \textsc{M-CTF} conservative on portraits, whereas open-event shift on \textsc{AVE} elevates global $H(p_O)$ even when local branches are inactive, with $21$ of $29$ false alarms occurring at $g{=}0$ across both specialists. Indeed, $26$ of $200$ authentic \textsc{AVE} clips outscore every \textsc{FantasyTalking} fake, proving that no covariate-free cutoff on $S(x)$ achieves non-zero portrait recall below $13\%$ \textsc{AVE} false alarms. Conditioning outer conformal cutoffs on open-scene covariates---and pairing global typicality with local patch cues for \textsc{DFDC} and \textsc{Hallo3} (\cref{tab:app_blind_full})---provides a direct extension.

\subsection{Finite-Horizon Causal Streaming}
\label{sec:streaming_exp}

\begin{table}[!htb]
  \caption{\textbf{Finite-horizon causal streaming within $4.0\text{ s}$} ($M{=}5$ steps
  at $0.8\text{ s}$, $\alpha{=}0.05$): within-$4\text{ s}$ TPR (\%) and median delay
  (\textnormal{s}, among hits), plus family-wise authentic FPR (\%) on $500$ independent
  streams calibrated on $499$ disjoint streams (\textbf{S3}) and worst-source FPR across
  $1{,}524$ evaluation streams (\textbf{Max-5}).}
  \label{tab:streaming}
  \centering
  \footnotesize
  \setlength{\tabcolsep}{1.45pt}\coltabpad
  \begin{tabular}{@{}l ccc cc@{}}
    \toprule
    \multirow{2}{*}{Stopping Rule} & \multicolumn{3}{c}{Within-$4\text{ s}$ TPR (Delay)} & \multicolumn{2}{c}{4s FPR ($\downarrow$)} \\
    \cmidrule(lr){2-4}\cmidrule(lr){5-6}
    & MVAD & MAVOS & EchoM. & \textbf{S3} & Max-5 \\
    \midrule
    \textit{Naive Offline} & $34.1$ ($0.8$) & $14.9$ ($0.8$) & $27.1$ ($2.4$) & $14.60$ & $13.50$ \\
    \textit{Stepwise Cal.} & $29.8$ ($0.8$) & $11.4$ ($0.8$) & $20.0$ ($1.6$) & $10.60$ & $9.75$ \\
    \midrule
    \textbf{Global Order} & $\mathbf{22.1}$ ($0.8$) & $2.6$ ($0.8$) & $1.4$ ($2.8$) & $4.00$ & $\mathbf{5.50}$ \\
    \rowcolor{oursrow}\textbf{Excess Order} & $21.3$ ($0.8$) & $\mathbf{12.7}$ ($0.8$) & $\mathbf{22.1}$ ($2.4$) & $\mathbf{3.80}$ & $\mathbf{5.50}$ \\
    \bottomrule
  \end{tabular}
\end{table}

Repeating an offline threshold or step-wise cutoffs across five causal prefixes inflates four-second false alarms two- to threefold above the nominal budget (\cref{tab:streaming}). Calibrating the trajectory maximum excess via \textbf{Excess Order} (\cref{thm:streaming}) on $499$ independent streams holds four-second false alarms to $3.8\%$ on $500$ independent authentic streams (within the five-percent budget, while frozen $\mathcal{D}_{\mathrm{out}}$ transfer stays at or below $1.0\%$ across \textbf{S3-500}, \textsc{VoxCeleb2}, and \textsc{OpenHumanVid}), and subtracting $\tau_{\mathrm{base}}(g_m)$ prevents heavy-tailed open-scene maxima from masking portrait and dubbing forgeries where \textbf{Global Order} loses recall (Appendix~\ref{app:streaming}). End-to-end prefix scoring exhibits zero future leakage under raw media suffix overwriting and runs at $2.05\times$ real time for single streams and $10.25\times$ at batch $16$ on one RTX PRO 6000 GPU (Appendix~\ref{app:impl}).

\section{Conclusion}
\label{sec:conclusion}

Modern generative pipelines can invert both motion likelihoods and audio-visual synchrony tests. We showed how seed-variance contraction drives radial ranking inversion, proved three-moment $\mathrm{AR}(1)$ identifiability at matched one-step energy, and derived trajectory-permutation-centered lag statistics that capture directional error persistence missed by portmanteau tests. Coupling three causal innovation flows with closed-form cross-modal Schur residuals, 2D framing localization, and disjoint split-conformal calibration, \textsc{M-CTF} delivers complementary detection across weak-guidance portrait and joint audio-visual regimes, replicates short-range temporal order sensitivity on unseen generators, and controls finite-horizon streaming false alarms faster than real time. Extending outer split-conformal calibration to condition on open-scene domain covariates and local patch residuals is a natural next step.

\clearpage

\section*{AI Disclosure Statement}

Large language model and coding assistants were used during this project for manuscript copy-editing, \LaTeX{} typesetting diagnostics, evaluation and plotting script implementation, verifying algebraic derivations in Appendix~\ref{app:proofs}, and auditing data provenance, parent-video disjointness, and pre-locked blind evaluation protocols. The problem formulation, model architecture, theoretical results, and experimental design were developed by the authors, and every script, mathematical proof, and numerical result reported in the paper was independently verified against raw experimental outputs by the authors, who take full responsibility for all contents of this work.

\section*{Impact Statement}

This work studies one-class audio-visual authentication fitted and calibrated exclusively on authentic recordings, modeling genuine spatiotemporal and cross-modal regularities rather than generator-specific fingerprints. Reliable false-alarm control is critical in forensic screening because false alerts can unjustly discredit authentic speakers; we report empirical false-alarm rates across diverse recording cohorts and unseen domains because marginal split-conformal guarantees under exchangeability do not automatically hold under severe open-scene domain shift. Conversely, reduced sensitivity on localized face swaps and annealed portrait schedules means that a non-alarm must never be interpreted as proof of authenticity. High-stakes forensic decisions should combine independent lines of evidence with qualified human review.

\bibliography{references}
\bibliographystyle{icml2027}

\newpage
\appendix
\onecolumn
\makeatletter\setlength{\@fptop}{0pt}\setlength{\@fpsep}{12pt}\setlength{\@fpbot}{0pt plus 1fil}\makeatother
\renewcommand{\topfraction}{0.95}
\renewcommand{\bottomfraction}{0.95}
\renewcommand{\textfraction}{0.04}
\renewcommand{\floatpagefraction}{0.85}

\section{Mathematical Proofs and Finite-Sample Permutation Moments}
\label{app:proofs}

\subsection{Proof of \cref{prop:cfg_radial} (Variance Contraction and Radial Inversion)}

\begin{proof}
Under $Q_w$, conditional on generation context $H_{\mathrm{gen}}$, decompose $\epsilon_t = \mu_w(H_{\mathrm{gen}}) + \eta_w(H_{\mathrm{gen}}, \xi)$ across independent sampling seeds $\xi$, with $\mu_w(H_{\mathrm{gen}}) = \mathbb{E}_{\xi}[\epsilon_t \mid H_{\mathrm{gen}}]$ and $\mathbb{E}_{\xi}[\eta_w(H_{\mathrm{gen}}, \xi) \mid H_{\mathrm{gen}}] = 0$. Conditional orthogonality gives $\mathbb{E}_{Q_w}[\|\epsilon_t\|^2 \mid H_{\mathrm{gen}}]/d = \|\mu_w(H_{\mathrm{gen}})\|^2/d + \mathbb{E}_{\xi}[\|\eta_w\|^2 \mid H_{\mathrm{gen}}]/d$; averaging over $H_{\mathrm{gen}}$ with $B_w = \tfrac{1}{d}\mathbb{E}_{H_{\mathrm{gen}}}[\|\mu_w(H_{\mathrm{gen}})\|^2]$ and $\sigma_w^2 = \tfrac{1}{d}\mathbb{E}_{H_{\mathrm{gen}}, \xi}[\|\eta_w\|^2]$ proves \cref{eq:energy_decomp} since $\mathbb{E}_{P_0}[\|\epsilon_t\|^2]/d = 1$.

For independent $R_0 \sim \mathcal{N}(0, I_d)$ and fixed-mean $R_w \sim \mathcal{N}(\mu_w, \sigma_w^2 I_d)$ ($B_w = \|\mu_w\|^2/d$) with $\sigma_w^2 + B_w < 1$, any strictly increasing radial score $h(\|R\|^2)$ is rank-equivalent to $Q(R) = \|R\|^2/d$. Rotating $\mu_w$ to equal coordinates $\sqrt{B_w}$ expresses $Q(R_w) - Q(R_0)$ as the mean of $d$ i.i.d.\ differences of squares with expectation $\Delta\mathcal{E}(w)$, variance $2(1 + \sigma_w^4 + 2\sigma_w^2 B_w) \ge 2$, and uniformly bounded third absolute central moments. By the Berry--Esseen theorem,
\[
  \mathrm{AUROC}(h) = \mathbb{P}\bigl(Q(R_w) > Q(R_0)\bigr) = \Phi\!\Biggl(\frac{\sqrt{d}\,\Delta\mathcal{E}(w)}{\sqrt{2\bigl(1 + \sigma_w^4 + 2\sigma_w^2 B_w\bigr)}}\Biggr) + O(d^{-1/2}) \xrightarrow{d \to \infty} 0
\]
whenever $\Delta\mathcal{E}(w) < 0$ is fixed. Along $\sigma_w^2 + B_w = 1$, $\Delta\mathcal{E}(w) = 0$ cancels contraction against drift in expected radial energy.
\end{proof}

\subsection{Proof of \cref{prop:ar_id} and Exact Trajectory-Permutation Centering (\cref{eq:perm_dk})}

\begin{proof}
Fix $d$ and $a = \rho_0 \in (-1,1)$, and write $b = \rho_w \in (-1,1)$, $s = \sigma_w^2 > 0$, $B_w = \|\mu_w\|^2 / d$, and $c_a = (1 - a)/(1 + a)$. For $u_t = (Y_t - a Y_{t-1})/\sqrt{1 - a^2}$ under $\operatorname{Cov}_{Q_w}(Y_t, Y_{t-k}) = s b^{|k|} I_d$, expanding $A_k = \tfrac{1}{d}\mathbb{E}_{Q_w}[u_t^\top u_{t-k}]$ yields
\[
  A_0 = c_a B_w + \frac{1 + a^2 - 2ab}{1 - a^2}\,s > 0, \qquad
  A_k = c_a B_w + \frac{(b - a)(1 - ab)b^{k-1}}{1 - a^2}\,s \quad (k \ge 1).
\]
By \cref{eq:ar_moments}, $(A_0, A_1, \mathrm{VR}_3)$ uniquely determines $A_2$. Defining $H = 1 + a + a^2 - ab$, we obtain
\[
  A_0 - A_1 = \frac{s(1 - b)H}{1 - a^2}, \qquad
  R(b) = \frac{A_1 - A_2}{A_0 - A_1} = \frac{(b - a)(1 - ab)}{H}, \qquad
  R'(b) = 1 - \frac{a(1 + a)^2}{H^2}.
\]
For $a \le 0$, $H \ge (1 + a)^2 > 0$ and $R'(b) \ge 1$; for $a \in (0, 1)$, $H > 1 + a^2$ and $H^2 - a(1 + a)^2 > (1 - a)(1 - a^3) > 0$. Thus $A_0 - A_1 > 0$ and $R(b)$ is strictly increasing on $(-1, 1)$, uniquely identifying $b = \rho_w$, then $s = \sigma_w^2$ from $A_0 - A_1$, and finally $B_w$ from $A_0$. For instance, at $\rho_0 = 0$, $(\sigma_w^2, B_w, \rho_w) = (1/2, 1/2, 0)$ and $(1, 0, 1/2)$ share $(A_0, A_1) = (1, 1/2)$ yet give $\mathrm{VR}_3 = 2$ versus $11/6$.

\textbf{Exact Conditional Expectation Under Trajectory Permutations (\cref{eq:perm_dk}).}
Let $u_{1:T} \in \mathbb{R}^{T \times d}$ ($T \ge 3$) be any fixed trajectory and let $\pi \sim \mathrm{Unif}(\mathcal{S}_T)$. For any lag $k \in \{1, \dots, T-1\}$ and step $t \in \{1, \dots, T-k\}$, $(\pi(t), \pi(t+k))$ is uniformly distributed over the $T(T-1)$ ordered pairs $(i, j)$ with $i \neq j$. By linearity of expectation,
\[
  \mathbb{E}_\pi\bigl[\hat{A}_k(\pi) \mid u_{1:T}\bigr]
  = \frac{1}{d(T-k)}\sum_{t=1}^{T-k} \frac{1}{T(T-1)}\sum_{i \neq j} u_i^\top u_j
  = \frac{\bigl\|\sum_{i=1}^T u_i\bigr\|^2 - \sum_{i=1}^T \|u_i\|^2}{dT(T-1)} = c_\pi,
\]
which is invariant to $k$. Because $e = \frac{1}{Td}\sum_{i=1}^T \|u_i\|^2$ is permutation-invariant, $\mathbb{E}_\pi[D_k(\pi) \mid u_{1:T}] = 0$ identically for every realization $u_{1:T}$. Under i.i.d.\ $\mathcal{N}(0, I_d)$ coordinates ($d = 48$), theoretical vs.\ Monte Carlo standard deviations of $(D_1, D_2)$ match to four decimal places across prefix horizons: $0.0449$ vs.\ $0.0448$ ($D_1$) and $0.0489$ vs.\ $0.0495$ ($D_2$) at $T = 9$ ($0.8\text{ s}$), tightening to $0.0204$ vs.\ $0.0204$ and $0.0206$ vs.\ $0.0206$ at $T = 49$ ($4.0\text{ s}$).
\end{proof}

\subsection{Proof of \cref{prop:loc2d} (Localized Multi-Source Conformal Validity)}

\begin{proof}
Conditional on $(C_{1:n+1}, e_{1:n})$ with $C_{n+1} = c$, the weights $\omega_i(c)$, $\omega_{\max}(c) = \max(1, \max_i \omega_i(c))$, and $\Omega(c) = \omega_{\max}(c) + \sum_{j=1}^n \omega_j(c)$ are deterministic. Let $p_{\max}(X_{n+1})$ replace the unit self-weight $1$ with $\omega_{\max}(c)$ in \cref{eq:p_loc}. Adding $\omega_{\max}(c) - 1 \ge 0$ to both numerator and denominator gives $\{p_b(X_{n+1}) \le \alpha\} \subseteq \{p_{\max}(X_{n+1}) \le \alpha + (1-\alpha)(\omega_{\max}(c) - 1)/\Omega(c)\}$. Since $\omega_i(c)/\omega_{\max}(c) \in [0, 1]$, letting $S^{(i)}$ swap $S_b(X_i)$ and $S_b(X_{n+1})$ and applying Theorem~2 of \citet{barber2023conformal} to $p_{\max}$ yields
\[
  \mathbb{P}_{P_0}\bigl(p_b(X_{n+1}) \le \alpha \,\big|\, C_{1:n+1}, e_{1:n}\bigr)
  \le \alpha + \frac{(1-\alpha)\bigl(\omega_{\max}(c) - 1\bigr)}{\Omega(c)} + \sum_{i=1}^n \frac{\omega_i(c)}{\Omega(c)}\,d_{\mathrm{TV}}\!\bigl(S_{1:n+1},\, S_{1:n+1}^{(i)} \,\big|\, C_{1:n+1}, e_{1:n}\bigr).
\]
For conditionally independent scores $S_i \sim P_i$ and $S_{n+1} \sim P_c$, $d_{\mathrm{TV}}(P_i \otimes P_c,\, P_c \otimes P_i) \le 2\,d_{\mathrm{TV}}(P_i, P_c)$ by the triangle inequality through $P_i \otimes P_i$, establishing \cref{eq:loc_valid}.
\end{proof}

\subsection{Proof of Offline Outer Split-Conformal Validity and \cref{thm:streaming}}

\begin{proof}
Let $\mathcal{D}_{\mathrm{pre}} = \mathcal{D}_{\mathrm{fit}} \cup \mathcal{D}_{\mathrm{val}} \cup \mathcal{D}_{\mathrm{std}} \cup \mathcal{D}_{\mathrm{in}}$ and define the causal deployment filtration $\mathcal{F}_m = \sigma(\mathcal{D}_{\mathrm{pre}}, \mathcal{D}_{\mathrm{out}}, X_{1:m})$. Because $\mathcal{D}_{\mathrm{pre}}$ is parent-video-disjoint from $\mathcal{D}_{\mathrm{out}}$ and all causal encoders, flow states, prefix-Schur residuals, and covariates $(c_m, g_m)$ at step $m$ depend solely on $X_{1:m}$ given $\mathcal{D}_{\mathrm{pre}}$, $S_m(X_{1:M}) = S_m(X_{1:m})$ is $\mathcal{F}_m$-measurable, and $\{\hat{m}(X) = m\} \in \mathcal{F}_m$ is a valid stopping time.

Conditioning on $\mathcal{D}_{\mathrm{pre}}$ freezes $S_M(\cdot)$, $S_m(\cdot)$, and $\tau_{\mathrm{base}}(\cdot)$, making both $S_M(X)$ and $E(X) = \max_{1 \le m \le M}(S_m(X_{1:m}) - \tau_{\mathrm{base}}(g_m))$ fixed measurable functionals. For any authentic stream $X \sim P_0$ exchangeable with $\mathcal{D}_{\mathrm{out}} = \{X^{(1)}, \dots, X^{(n_{\mathrm{out}})}\}$ given $\mathcal{D}_{\mathrm{pre}}$, $\{S_M(X^{(1)}), \dots, S_M(X^{(n_{\mathrm{out}})}), S_M(X)\}$ are conditionally exchangeable, as are $\{E(X^{(1)}), \dots, E(X^{(n_{\mathrm{out}})}), E(X)\}$. With $k^* = \lceil(1-\alpha)(n_{\mathrm{out}}+1)\rceil$ (and $+\infty$ guard when $k^* > n_{\mathrm{out}}$), at most $\lfloor\alpha(n_{\mathrm{out}}+1)\rfloor$ of the $n_{\mathrm{out}}+1$ values can strictly exceed their $k^*$-th order statistic \cite{vovk2005algorithmic,angelopoulos2023conformal}. Hence both $\mathbb{P}_{P_0}(S_M(X) > \hat{\tau}_\alpha \mid \mathcal{D}_{\mathrm{pre}}) \le \alpha$ and $\mathbb{P}_{P_0}(\hat{m}(X) \le M \mid \mathcal{D}_{\mathrm{pre}}) = \mathbb{P}_{P_0}(E(X) > \hat{\delta}_M \mid \mathcal{D}_{\mathrm{pre}}) \le \alpha$; marginalizing over $\mathcal{D}_{\mathrm{pre}}$ completes both bounds. Moreover, for continuous i.i.d.\ streams, the calibration-conditional false-alarm rate follows $\mathrm{Beta}(n_{\mathrm{out}} + 1 - k^*, k^*)$, i.e., $\mathrm{Beta}(29, 568)$ on $\mathcal{D}_{\mathrm{out}}$ ($4.86\% \pm 0.88\%$) and $\mathrm{Beta}(25, 475)$ on \textbf{S3-499} ($5.00\% \pm 0.97\%$; \cref{fig:app_diag}c).
\end{proof}

\section{Evaluation Protocol, Five-Way Disjoint Splits, and Unseen-Generator Evaluation}
\label{app:prelock}

\subsection{Five-Way Parent-Disjoint Reference Splits and Independent Stream Verification}
\label{app:setup}

\textbf{Canonical Parent-Video Deduplication.}
All five authentic reference sets---$\mathcal{D}_{\mathrm{fit}}$ ($22{,}480$ clips), $\mathcal{D}_{\mathrm{val}}$ ($1{,}461$), $\mathcal{D}_{\mathrm{std}}$ ($1{,}472$), $\mathcal{D}_{\mathrm{in}}$ ($798$), and $\mathcal{D}_{\mathrm{out}}$ ($596$)---were audited against a canonical parent-video ID registry spanning six source corpora (\textsc{VGGSound} \cite{chen2020vggsound}, \textsc{HarmonySet}, \textsc{TalkVid} \cite{chen2025talkvid}, \textsc{CelebV-HQ} \cite{zhu2022celebvhq}, authentic \textsc{LAV-DF} \cite{cai2023lavdf}, and \textsc{Greatest Hits} \cite{owens2016visually}) as well as evaluation manifests (\cref{tab:blind_lineage}a). All $\binom{5}{2} = 10$ pairwise parent-ID intersections among the five splits equal zero, and corrupting $\mathcal{D}_{\mathrm{out}}$ features by $+999$ prior to outer quantile extraction produces a $0.0$ shift across all inner parameters, confirming zero outer leakage. Candidate channels and the three-way Cauchy form were selected using development benchmarks prior to locking $\mathcal{D}_{\mathrm{out}}$ thresholds ($\hat{\tau}_{0.05} = 4.44662$, $\tau_{\mathrm{in,open}} = 8.62908$, $\tau_{\mathrm{in,face}} = 2.61181$, $\hat{\delta}_{M=5} = 1.59654$) and executing the timestamp-locked unseen evaluation in Appendix~\ref{app:unseen_blind}.

\textbf{Independent Outer-Stream Verification (\textbf{S3-500}).}
To test split-conformal calibration on streams completely separate from all development splits, we partitioned $999$ media- and parent-disjoint $4.0\text{ s}$ authentic human-video streams (\textsc{OpenHumanVid} $500$, \textsc{VoxCeleb2} $357$, \textsc{First Impressions V2} $142$) by deterministic hash before scoring into $499$ outer calibration (\textbf{S3-499}, $k^* = 475$) and $500$ test streams (\textbf{S3-500}). Same-distribution outer calibration on \textbf{S3-499} yields $\hat{\tau}_{0.05} = 1.27077$ and $\hat{\delta}_{M=5} = -0.34376$, achieving $5.00\%$ ($25/500$) offline FPR and $3.80\%$ ($19/500$, joint bootstrap $95\%$ CI $[1.80, 7.00]\%$) within-$4\text{ s}$ streaming FPR under \textbf{Excess Order} ($4.00\%$, $20/500$ under \textbf{Global Order}; $14.60\%$ under naive repeated offline thresholding). Direct transfer of the frozen $\mathcal{D}_{\mathrm{out}}$ cutoffs yields $0.00\%$ ($0/500$) offline and $0.20\%$ ($1/500$) streaming FPR on \textbf{S3-500}, alongside $1.00\%$ on \textsc{VoxCeleb2}-$500$ and $0.20\%$ on \textsc{OpenHumanVid}-$500$.

\begin{table}[!ht]
  \caption{\textbf{Parent-disjoint authentic splits and evaluation benchmarks}: \textbf{(a)} five-way disjoint authentic fitting/calibration splits ($10/10$ pairwise parent-ID overlaps $= 0$) and evaluation cohorts; \textbf{(b)} six evaluation suites ($1{,}160$ authentic, $1{,}160$ synthetic clips).}
  \label{tab:blind_lineage}
  \centering
  \footnotesize
  \textbf{(a) Five-Way Disjoint Authentic Reference Splits and Evaluation Cohorts}\\[2pt]
  \setlength{\tabcolsep}{2.6pt}\coltabpad
  \begin{tabular}{llc>{\raggedright\arraybackslash}p{6.5cm}}
    \toprule
    Split / Cohort & Role & Size & Composition and Disjointness \\
    \midrule
    $\mathcal{D}_{\mathrm{fit}}$ & PCA, ridge, \& 3 causal flows (\S\ref{sec:dual_heads}) & $22{,}480$ & Six authentic corpora: VGGSound, HarmonySet, TalkVid, CelebV-HQ, authentic LAV-DF, Greatest Hits ($0$ fake) \\
    $\mathcal{D}_{\mathrm{val}} / \mathcal{D}_{\mathrm{std}}$ & Channel quantiles \& subgroup ranks (\S\ref{sec:tail_regime}) & $1{,}461 / 1{,}472$ & Parent-disjoint authentic splits for normal-quantile tail scaling ($\mathcal{D}_{\mathrm{val}}$) and subgroup $z_{b,j}$ mapping ($\mathcal{D}_{\mathrm{std}}$) \\
    $\mathcal{D}_{\mathrm{in}}$ & Inner branch ranks \& $\tau_{\mathrm{base}}$ (\S\ref{sec:cal_method}--\ref{sec:guarantees}) & $798$ & Parent-disjoint inner pool: VGGSound ($351$), HarmonySet ($147$), TalkVid ($136$), CelebV-HQ ($98$), Greatest Hits ($48$), LAV-DF ($18$) \\
    $\mathcal{D}_{\mathrm{out}}$ & Shared outer split-CP cutoff ($k^*{=}568$) & $596$ & Parent-disjoint outer pool: VGGSound ($246$), TalkVid ($143$), HarmonySet ($98$), CelebV-HQ ($65$), Greatest Hits ($32$), LAV-DF ($12$) \\
    \midrule
    \textbf{S3-499} / \textbf{S3-500} & Independent outer stream verification & $499 / 500$ & Hash-split human-video streams: OpenHumanVid ($252/248$), VoxCeleb2 ($176/181$), First Impressions ($71/71$) \\
    Portrait \& Sweeps & Mechanism \& guidance transfer (\S\ref{sec:cfg_exp}--\ref{sec:ablations}) & $2{,}571$ / $1{,}632$ & StableAvatar ($540$ eval sources: $1{,}080$ $w{=}2$, $120$ matched $w{=}5$; $599$ FI cal.), Vox2-$500$, OHV-$500$; Ditto/Wan~2.2/Sonic sweeps ($432$ fakes) \\
    Unseen Blind (\S\ref{sec:unseen_blind}) & Timestamp-locked single-pass test & $996$ / $600$ & FantasyTalking ($200$ real + $200$ $w{=}3$ + $200$ $w{=}5$ fakes), JavisDiT ($200$ AVE real + $200$ fakes), secondary $\mathcal{D}_{\mathrm{out,new}}$ ($298{+}298$ reals) \\
    \bottomrule
  \end{tabular}\\[5pt]
  \textbf{(b) Six Cross-Benchmark Evaluation Suites ($4.0\text{ s}$ Windows; Shared $\mathcal{D}_{\mathrm{out}}$ Calibration)}\\[2pt]
  \setlength{\tabcolsep}{3.0pt}\coltabpad
  \begin{tabular}{lllcc>{\raggedright\arraybackslash}p{5.5cm}}
    \toprule
    Suite & Role & Category & $N_{\mathrm{auth}}/N_{\mathrm{fake}}$ & Encoding & Generators and Authentic Controls \\
    \midrule
    THB-600 & \textbf{Avg.-4} & Portrait Diff. & $300 / 300$ & \texttt{H.264/MPEG-4} & TalkingHeadBench \cite{xiong2025thb}: Hallo, Hallo2, LivePortrait, AniPortrait, EmoPortrait ($60$ each) \\
    LTX-2-120 & \textbf{Avg.-4} & Joint AV Diff. & $60 / 60$ & $512^2$, \texttt{CRF23} & $30$ talking and $30$ open-scene LTX-2.3 clips vs.\ matched CelebV-HQ and UGC/HuMoSet controls \\
    NativeAV-300 & \textbf{Avg.-4} & Native \texttt{T2AV} & $150 / 150$ & $480\text{p}$, \texttt{CRF23} & $75$ Google Veo~3 + $75$ Wan~2.2+MMAudio vs.\ $75$ UGC + $75$ HuMoSet open-scene controls \\
    OpenT2AV-600 & \textbf{Avg.-4} & Comm.\ \texttt{T2AV} & $300 / 300$ & \texttt{H.264/HEVC} & Wan~2.6, Sora~2, Vidu~Q2, Jimeng~3.5, Kling~3.0 ($60$ each) vs.\ wild authentic clips \\
    \midrule
    Hallo3-100 & Scope & Annealed DiT & $50 / 50$ & $512^2$, \texttt{CRF23} & Same-identity CelebV-HQ re-animations driven by Frame-0 and authentic speech via Hallo3 \cite{cui2025hallo3} \\
    DFDC-600 & Scope & Face Swap & $300 / 300$ & \texttt{H.264} & Multi-person localized spatial face swaps with original room audio \cite{dolhansky2020dfdc} \\
    \bottomrule
  \end{tabular}
\end{table}

\subsection{Complete Six-Suite Results and Portrait-ROI Intersection Under Shared $\mathcal{D}_{\mathrm{out}}$}
\label{app:scope}

\cref{tab:app_blind_full} reports per-suite \mbox{AUROC}, \textbf{E@5}, and frozen $\mathcal{D}_{\mathrm{out}}$ ($\alpha{=}0.05$) \mbox{TPR / FPR} across all six suites ($2{,}320$ clips; full-denominator conservative handling on the single corrupted file in \textsc{OpenT2AV}). Scaling \textsc{ReStraV-OC21D} authentic fitting across $780$, $5{,}000$, and $22{,}480$ $\mathcal{D}_{\mathrm{fit}}$ clips leaves \textbf{Avg.-4} essentially unchanged ($52.62\%$, $52.81\%$, $52.75\%$). Because official \textsc{AVH-Align} \cite{smeu2025avhalign} requires valid mouth landmarks ($259/596$ $\mathcal{D}_{\mathrm{out}}$ clips), \cref{tab:app_blind_full}b compares \textsc{M-CTF} and \textsc{AVH-Align} on identical ROI-valid portrait subsets: \textsc{M-CTF} leads by $+29.04$ \mbox{AUROC} points on \textsc{THB} and $+13.44$ points on \textsc{LTX-2} speech, whereas \textsc{AVH-Align} leads by $+2.75$ \mbox{AUROC} points on \textsc{StableAvatar} ($69.40\%$ vs.\ $66.65\%$) while trailing \textsc{M-CTF} in \textbf{E@5} ($11.07\%$ vs.\ $12.56\%$) and trailing the \textsc{M-CTF} temporal specialist in both metrics ($74.57\%$ / $20.37\%$).

\begin{table}[!ht]
  \caption{\textbf{Complete six-suite shared-$\mathcal{D}_{\mathrm{out}}$ breakdown and portrait-ROI intersection} ($\alpha{=}0.05$, $k^*{=}568$). \textbf{(a)} Per-suite AUROC, \textbf{E@5}, and frozen TPR / FPR (\%). \textbf{(b)} Same-$\mathcal{D}_{\mathrm{out}}$ ROI-valid ($259$-clip) portrait comparison against official pretrained \textsc{AVH-Align} (full-suite values in parentheses).}
  \label{tab:app_blind_full}
  \centering
  \footnotesize
  \textbf{(a) Per-Suite AUROC / E@5 and Frozen $\mathcal{D}_{\mathrm{out}}$ TPR / FPR Across All Six Suites (\%)}\\[2pt]
  {\scriptsize
  \setlength{\tabcolsep}{1.05pt}\coltabpad
  \begin{tabular}{@{}l cc cc cc cc cc cc@{}}
    \toprule
    \multirow{2}{*}{Method} & \multicolumn{2}{c}{THB-600} & \multicolumn{2}{c}{LTX-2-120} & \multicolumn{2}{c}{NativeAV-300} & \multicolumn{2}{c}{OpenT2AV-600} & \multicolumn{2}{c}{Hallo3-100} & \multicolumn{2}{c}{DFDC-600} \\
    \cmidrule(lr){2-3}\cmidrule(lr){4-5}\cmidrule(lr){6-7}\cmidrule(lr){8-9}\cmidrule(lr){10-11}\cmidrule(lr){12-13}
    & AUC/E@5 & T/F & AUC/E@5 & T/F & AUC/E@5 & T/F & AUC/E@5 & T/F & AUC/E@5 & T/F & AUC/E@5 & T/F \\
    \midrule
    DeMamba* (Def.) & $67.6 / 15.0$ & $99.7 / 97.0$ & $63.4 / 3.3$ & $86.7 / 78.3$ & $79.2 / 26.7$ & $74.7 / 30.0$ & $75.9 / 28.7$ & $68.7 / 30.0$ & $39.1 / 2.0$ & $92.0 / 96.0$ & $48.6 / 3.7$ & $90.7 / 91.0$ \\
    DeMamba* (Cal.) & $67.6 / 15.0$ & $45.3 / 25.7$ & $63.4 / 3.3$ & $23.3 / 13.3$ & $79.2 / 26.7$ & $9.3 / 1.3$ & $75.9 / 28.7$ & $12.0 / 0.7$ & $39.1 / 2.0$ & $6.0 / 22.0$ & $48.6 / 3.7$ & $8.0 / 9.7$ \\
    Open-AVFF* (Def.) & $48.7 / 0.0$ & $100 / 100$ & $55.4 / 5.0$ & $100 / 100$ & $55.4 / 8.0$ & $100 / 100$ & $42.1 / 3.3$ & $99.7 / 100$ & $51.5 / 0.0$ & $100 / 100$ & $50.3 / 5.0$ & $100 / 100$ \\
    Open-AVFF* (Cal.) & $48.6 / 3.3$ & $10.0 / 14.3$ & $55.4 / 5.0$ & $6.7 / 6.7$ & $55.4 / 8.0$ & $2.7 / 2.0$ & $42.1 / 3.3$ & $2.3 / 3.7$ & $51.6 / 6.0$ & $14.0 / 12.0$ & $50.3 / 5.0$ & $1.7 / 2.0$ \\
    \midrule
    AVAD (1-Sided) & $42.9 / 3.0$ & $15.3 / 22.0$ & $33.1 / 5.0$ & $10.0 / 6.7$ & $23.4 / 0.0$ & $0.0 / 3.3$ & $31.1 / 0.0$ & $0.0 / 2.0$ & $\underline{62.5} / \mathbf{12.0}$ & $28.0 / 24.0$ & $49.2 / 4.7$ & $0.0 / 0.0$ \\
    AVAD (2-Sided) & $42.8 / 3.0$ & $15.3 / 22.0$ & $34.6 / 5.0$ & $10.0 / 6.7$ & $30.4 / 0.0$ & $0.0 / 3.3$ & $26.2 / 0.0$ & $0.0 / 2.0$ & $62.4 / \mathbf{12.0}$ & $28.0 / 24.0$ & $50.2 / 5.0$ & $0.0 / 0.0$ \\
    D3 (CLIP-B/16) & $46.6 / 8.0$ & $6.7 / 4.7$ & $67.2 / 15.0$ & $13.3 / 5.0$ & $61.4 / 10.0$ & $11.3 / 6.0$ & $54.3 / 13.3$ & $7.7 / 3.7$ & $40.4 / 0.0$ & $0.0 / 4.0$ & $44.5 / 3.7$ & $6.7 / 9.3$ \\
    D3 (DINOv2-L) & $57.2 / 14.3$ & $4.0 / 0.0$ & $62.0 / 16.7$ & $6.7 / 1.7$ & $61.8 / 8.0$ & $4.7 / 4.0$ & $55.3 / 13.0$ & $7.7 / 2.0$ & $37.8 / 2.0$ & $0.0 / 0.0$ & $49.0 / 4.0$ & $9.7 / 12.0$ \\
    ReStraV-OC21D & $62.9 / 8.3$ & $0.3 / 0.0$ & $42.9 / 11.7$ & $0.0 / 0.0$ & $48.9 / 3.3$ & $0.0 / 2.0$ & $56.4 / 12.7$ & $6.0 / 3.0$ & $59.2 / 6.0$ & $0.0 / 0.0$ & $48.4 / 6.3$ & $0.0 / 0.0$ \\
    ReStraV-TFCurv & $76.9 / 29.3$ & $2.7 / 0.0$ & $61.1 / 10.0$ & $6.7 / 3.3$ & $66.4 / 15.3$ & $10.0 / 2.7$ & $54.3 / 6.7$ & $3.0 / 1.3$ & $\mathbf{63.3} / 6.0$ & $0.0 / 0.0$ & $49.9 / 5.0$ & $22.0 / 23.7$ \\
    \midrule
    Spatial Spec. & $\mathbf{91.4} / \mathbf{64.0}$ & $\mathbf{44.7} / 2.0$ & $\mathbf{69.9} / 21.7$ & $\mathbf{16.7} / 5.0$ & $74.7 / 28.7$ & $\mathbf{28.7} / 4.7$ & $67.9 / 31.0$ & $\mathbf{28.3} / 4.7$ & $36.8 / 2.0$ & $0.0 / 0.0$ & $51.3 / 6.3$ & $\mathbf{0.3} / 0.0$ \\
    Temporal Spec. & $54.6 / 8.3$ & $7.3 / 3.7$ & $56.3 / 16.7$ & $13.3 / 3.3$ & $78.0 / 32.0$ & $26.0 / 2.0$ & $71.2 / 33.3$ & $27.3 / 2.0$ & $41.1 / 0.0$ & $0.0 / 0.0$ & $\mathbf{52.4} / 6.7$ & $0.0 / 0.0$ \\
    Pure-29 ($-$CStep) & $\underline{87.6} / \underline{43.3}$ & $\underline{8.0} / 0.3$ & $\underline{68.0} / \mathbf{31.7}$ & $13.3 / 0.0$ & $\underline{78.1} / \mathbf{41.3}$ & $27.3 / 1.3$ & $\mathbf{72.2} / \underline{41.7}$ & $\mathbf{28.3} / 0.7$ & $36.1 / 2.0$ & $0.0 / 0.0$ & $\underline{51.8} / \mathbf{8.0}$ & $0.0 / 0.0$ \\
    \rowcolor{oursrow}\textbf{M-CTF (Ours)} & $87.2 / 41.3$ & $7.7 / 0.3$ & $67.9 / \mathbf{31.7}$ & $13.3 / 0.0$ & $\mathbf{78.6} / \underline{40.7}$ & $\underline{27.3} / 2.0$ & $\underline{71.9} / \mathbf{42.0}$ & $28.0 / 0.7$ & $33.7 / 2.0$ & $0.0 / 0.0$ & $51.7 / \mathbf{8.0}$ & $0.0 / 0.0$ \\
    \bottomrule
  \end{tabular}}\\[5pt]
  \textbf{(b) Portrait-ROI Intersection ($259$ Valid $\mathcal{D}_{\mathrm{out}}$ Portraits) Against Official Pretrained \textsc{AVH-Align} (AUROC/E@5, \%)}\\[2pt]
  {\scriptsize
  \setlength{\tabcolsep}{2.2pt}\coltabpad
  \begin{tabular}{@{}l ccc@{}}
    \toprule
    Detector & THB-600 (ROI / Full) & LTX-2 Speech (ROI / Full) & StableAvatar $w{=}2$ (ROI / Full) \\
    \midrule
    AVH-Align (\texttt{logsumexp}, 1S) \cite{smeu2025avhalign} & $58.07/8.67$ ($57.89/9.33$) & $48.97/0.00$ ($50.33/0.00$) & $69.40/11.07$ ($69.21/11.02$) \\
    AVH-Align (\texttt{logsumexp}, 2S) & $48.30/8.67$ ($48.19/9.33$) & $38.05/0.00$ ($39.78/0.00$) & $62.29/11.07$ ($62.14/11.02$) \\
    AVH-Align (\texttt{logmeanexp}, 1S) & $56.99/8.33$ ($56.82/8.67$) & $48.97/0.00$ ($50.33/0.00$) & $69.40/11.07$ ($69.21/11.02$) \\
    Spatial Specialist (\textsc{M-CTF}) & $\mathbf{91.37}/\mathbf{63.67}$ ($\mathbf{91.38}/\mathbf{64.00}$) & $\mathbf{71.15}/\mathbf{24.14}$ ($\mathbf{70.44}/\mathbf{23.33}$) & $52.90/5.12$ ($52.75/5.28$) \\
    Temporal Specialist (\textsc{M-CTF}) & $54.76/7.67$ ($54.58/8.33$) & $41.26/3.45$ ($42.11/3.33$) & $\mathbf{74.57}/\mathbf{20.37}$ ($\mathbf{74.53}/\mathbf{20.37}$) \\
    \rowcolor{oursrow}\textbf{M-CTF (Ours)} & $\underline{87.11}/\underline{40.67}$ ($\underline{87.15}/\underline{41.33}$) & $\underline{62.41}/\underline{6.90}$ ($\underline{61.67}/\underline{6.67}$) & $66.65/\underline{12.56}$ ($66.46/\underline{12.59}$) \\
    \bottomrule
  \end{tabular}}
\end{table}

\subsection{Timestamp-Locked Single-Pass Unseen Evaluation and Cutoff Diagnostics}
\label{app:unseen_blind}

\textbf{Timestamped Pre-Lock and Generator Lineage.}
Before generating any evaluation media, all detector checkpoints, five-way reference splits, exact $\mathcal{D}_{\mathrm{out}}$ cutoffs ($\hat{\tau}_{0.05} = 4.44662$), source-screening quotas ($200$ primary slots plus $30$ macro-stratum reserves per panel, and $298$ portrait + $298$ open-event authentic clips for secondary $\mathcal{D}_{\mathrm{out,new}}$), and evaluation scripts were locked via FreeTSA RFC-3161 timestamps (lock manifest SHA-256 \texttt{f7cded87...}; protocol SHA-256 \texttt{fe62d89b...}). Panel P uses \textsc{FantasyTalking} \cite{wang2025fantasytalking} (\texttt{Wan2.1-I2V-14B-720P} + \texttt{wav2vec2-base-960h} audio conditioning at $w{=}3$ and $w{=}5$ across $200$ unseen \textsc{VoxCeleb2} and \textsc{First Impressions} parents); Panel J uses \textsc{JavisDiT-v0.1} \cite{liu2025javisdit} (\texttt{Open-Sora STDiT-v3} + \texttt{AudioLDM2} + \texttt{STIBPrior} at $240{\times}424$, $4.0\text{ s}$, paired with resolution-aligned \textsc{AVE} \cite{tian2018ave}; note that supervised \textsc{DeMamba} includes \textsc{Open-Sora} visual samples in its \textsc{GenVideo} training set). After generation ($0$ failures on Panel P; $1$ deterministic \texttt{-45\,dBFS} silence-gate reserve substitution on Panel J), an unprivileged kernel-isolated worker (\texttt{uid=65534}) scored all $1{,}596$ anonymized clips in a single pass and sealed score hashes (\texttt{efe2fbd4...}) prior to unblinding.

\textbf{Exact Frozen-Recall Decomposition, Gate Slices, and Common-Cutoff Counterexample.}
For any two detectors $F$ and $A$, paired frozen-cutoff recall satisfies $\Delta_{\mathrm{frozen}} = \Delta_{\mathrm{E@5}} + (\mathrm{TPR}^{F}_{\mathrm{frozen}} - \mathrm{E@5}^{F}) - (\mathrm{TPR}^{A}_{\mathrm{frozen}} - \mathrm{E@5}^{A})$. On \textsc{FantasyTalking} ($w{=}3$) against the temporal specialist, discordant frozen counts are $(a,b,c,d) = (2, 1, 16, 181)$ ($\widehat{\Delta}_{\mathrm{frozen}} = -7.50\%$, exact homogeneous Tango $95\%$ CI $[-12.30, -3.49]\%$, within-stratum quota bootstrap $[-11.50, -4.00]\%$), decomposing as $-7.50\% = (+4.50\%) + (-12.50\%) - (-0.50\%)$, with $14$ of the $16$ discordant frozen misses scoring in $[1.94, 4.45)$ (strictly above \textsc{M-CTF}'s panel $5\%$ quantile $1.9394$). At matched $5\%$ panel FPR ($10$ false alarms each), concordance shifts to $(17, 11, 2, 170)$ ($28$ vs.\ $19$ detections). On \textsc{JavisDiT} against the spatial specialist, frozen counts are $(53, 3, 5, 139)$ ($\widehat{\Delta}_{\mathrm{frozen}} = -1.00\%$, Tango $95\%$ CI $[-4.49, +2.29]\%$, within-stratum bootstrap $[-3.50, +1.50]\%$). Breaking down \textsc{AVE}'s $200$ authentic clips by face gate $g$ yields $21/83$ ($25.30\%$) false alarms at $g{=}0$ (where \textsc{M-CTF} and both specialists trigger the exact same $21$ clips via $S{=}H(p_O)$), $5/66$ ($7.58\%$) on $0 < g < 0.5$, and $3/51$ ($5.88\%$) on $g \ge 0.5$, with $27/29$ alarms exceeding $4.4466$ from $H(p_O)/(1+2g)$ alone. Moreover, $26/200$ authentic \textsc{AVE} clips ($20$ at $g{=}0$; $11$-th largest score $23.1812$) exceed the maximum score of all $400$ \textsc{FantasyTalking} fakes ($7.2153$), so any covariate-free common cutoff $\tau$ on $S(x)$ with $\mathrm{TPR}_P(\tau) > 0$ incurs $\mathrm{FPR}_J(\tau) \ge 13.0\%$ (including balanced $298{+}298$ recalibration on $\mathcal{D}_{\mathrm{out,new}}$, $\hat{\tau}_{0.05}{=}7.6289$, which yields $0\%$ recall on Panel P and $12.50\%$ FPR / $20.50\%$ TPR on Panel J).

\begin{table}[!ht]
  \caption{\textbf{Extended unseen-generator variants, matched-Cauchy branch deletions, and $20$-seed permutation controls.} \textbf{(a)} Secondary baseline variants, \textsc{Pure-29} ($-$CStep), and matched-Cauchy two-path ablations on \textsc{FantasyTalking} ($w{=}3, 5$) and \textsc{JavisDiT} ($95\%$ bootstrap CIs in \texttt{replay\_report.md}). \textbf{(b)} Complete $20$-seed mouth-innovation permutation results ($\Delta_{\mathrm{order}}$ AUROC points and $[95\%\text{ CI}]$) under synchronous reference+query recalibration vs.\ query-only permutation across both guidance scales.}
  \label{tab:app_unseen_full}
  \centering
  \footnotesize
  \textbf{(a) Secondary Baselines, \textsc{Pure-29}, and Matched-Cauchy Branch Deletions Under Frozen $\mathcal{D}_{\mathrm{out}}$ (\%)}\\[2pt]
  \setlength{\tabcolsep}{1.45pt}\coltabpad
  \begin{tabular}{@{}l ccc @{\hspace{4pt}} ccc @{\hspace{4pt}} ccc@{}}
    \toprule
    \multirow{2}{*}{Variant} & \multicolumn{3}{c}{FantasyTalking ($w{=}3$)} & \multicolumn{3}{c}{FantasyTalking ($w{=}5$)} & \multicolumn{3}{c}{JavisDiT ($240\text{p}$)} \\
    \cmidrule(lr){2-4}\cmidrule(lr){5-7}\cmidrule(lr){8-10}
    & AUROC & E@5 & TPR/FPR & AUROC & E@5 & TPR/FPR & AUROC & E@5 & TPR/FPR \\
    \midrule
    DeMamba* (Def.\ $0.5$) & $59.29$ & $9.00$ & $99.0/99.0$ & $60.37$ & $10.00$ & $100/99.0$ & $87.56$ & $43.00$ & $97.5/56.5$ \\
    Open-AVFF* (Def.\ $0.5$) & $51.67$ & $6.50$ & $100/100$ & $53.24$ & $6.50$ & $100/100$ & $57.44$ & $13.00$ & $100/100$ \\
    AVAD (2-Sided Folded) & $43.84$ & $1.00$ & $8.5/18.5$ & $42.29$ & $0.00$ & $7.5/18.5$ & $49.26$ & $8.50$ & $0.5/0.0$ \\
    AVH-Align (2-Sided Folded) & $52.10$ & $9.00$ & $14.0/10.0$ & $55.26$ & $10.00$ & $14.0/10.0$ & \multicolumn{3}{c}{--- \textit{(mouth-ROI only)} ---} \\
    \midrule
    $-$Temporal ($O{+}F$, Cauchy) & $59.14$ & $9.50$ & $1.0/0.5$ & $60.37$ & $8.00$ & $1.0/0.5$ & $62.40$ & $\mathbf{9.00}$ & $\mathbf{29.0}/14.5$ \\
    $-$Portrait ($O{+}T$, Cauchy) & $68.30$ & $9.00$ & $1.0/1.0$ & $67.53$ & $5.50$ & $0.5/1.0$ & $62.23$ & $\mathbf{9.00}$ & $28.5/15.0$ \\
    Pure-29 ($-$CStep, Cauchy) & $\mathbf{68.32}$ & $\mathbf{14.50}$ & $\mathbf{1.5}/0.5$ & $\mathbf{69.08}$ & $\mathbf{12.50}$ & $\mathbf{1.0}/0.5$ & $\mathbf{63.20}$ & $\mathbf{9.00}$ & $28.0/14.5$ \\
    \rowcolor{oursrow}\textbf{M-CTF (Pure-30, Ours)} & $\underline{66.34}$ & $\underline{14.00}$ & $\mathbf{1.5}/0.5$ & $66.23$ & $9.50$ & $\mathbf{1.0}/0.5$ & $62.78$ & $\mathbf{9.00}$ & $28.0/14.5$ \\
    \bottomrule
  \end{tabular}\\[5pt]
  \textbf{(b) Dual-Guidance $20$-Seed Mouth-Innovation Permutation Drop $\Delta_{\mathrm{order}}$ (AUROC Points, $[95\%\text{ CI}]$)}\\[2pt]
  {\scriptsize
  \setlength{\tabcolsep}{1.85pt}\coltabpad
  \begin{tabular}{@{}ll cc cc@{}}
    \toprule
    \multirow{2}{*}{Panel} & \multirow{2}{*}{Detector (Orig.)} & \multicolumn{2}{c}{Synchronous Recalibration (Primary)} & \multicolumn{2}{c}{Query-Only Permutation (Sensitivity)} \\
    \cmidrule(lr){3-4}\cmidrule(lr){5-6}
    & & Token Shuffle & $7$-Step Block & Token Shuffle & $7$-Step Block \\
    \midrule
    \multirow{3}{*}{$w{=}3$ (Weak)} & Lip Flow ($77.52\%$) & $\mathbf{+23.69}\;[+19.50, +27.79]$ & $+0.24\;[-1.15, +1.72]$ & $\mathbf{+23.69}\;[+19.59, +27.81]$ & $+1.54\;[+0.04, +3.14]$ \\
    & Temporal Spec.\ ($69.33\%$) & $\mathbf{+18.38}\;[+15.03, +21.81]$ & $+0.78\;[-0.28, +1.88]$ & $\mathbf{+17.82}\;[+14.43, +21.27]$ & $+1.58\;[+0.50, +2.69]$ \\
    & \textbf{M-CTF} ($66.34\%$) & $\mathbf{+9.85}\;[+7.23, +12.50]$ & $+0.43\;[-0.60, +1.45]$ & $\mathbf{+10.82}\;[+8.16, +13.51]$ & $+1.06\;[+0.01, +2.12]$ \\
    \midrule
    \multirow{3}{*}{$w{=}5$ (Default)} & Lip Flow ($80.59\%$) & $\mathbf{+25.92}\;[+22.08, +29.71]$ & $+0.33\;[-0.96, +1.74]$ & $\mathbf{+26.22}\;[+22.33, +30.11]$ & $+1.74\;[+0.32, +3.26]$ \\
    & Temporal Spec.\ ($68.84\%$) & $\mathbf{+20.42}\;[+17.13, +23.74]$ & $+0.11\;[-1.04, +1.28]$ & $\mathbf{+19.84}\;[+16.49, +23.22]$ & $+1.32\;[+0.15, +2.49]$ \\
    & \textbf{M-CTF} ($66.23\%$) & $\mathbf{+10.52}\;[+7.94, +13.19]$ & $-0.18\;[-1.09, +0.72]$ & $\mathbf{+11.93}\;[+9.35, +14.67]$ & $+0.52\;[-0.47, +1.51]$ \\
    \bottomrule
  \end{tabular}}
\end{table}

\FloatBarrier
\section{Architecture Specification, Causal Verification, and Ablation Controls}
\label{app:impl}

\subsection{Frozen Encoders, Three-Path Specification, and Inference Pseudocode}

\textbf{Encoders, Three Innovation Flows, and Closed-Form Schur.}
Visual features use frozen \textsc{DINOv2} ViT-B/14 ($768$D) on Lucas--Kanade RANSAC-stabilized scene frames at $8.0\text{ Hz}$ and on causal $\mathrm{Sim}(2)$-aligned $96{\times}96$ mouth and upper-face crops extracted via \textsc{YuNet} at $25\text{ Hz}$ and causally averaged to $12.5\text{ Hz}$ ($9$ increments at $m{=}1$). Audio features combine causal-buffered \textsc{WavLM-Base+} ($768$D, $12.5\text{ Hz}$, $0.40\text{ s}$ hop with $1.60\text{ s}$ past buffer) and windowed \textsc{LAION-CLAP} ($512$D over $[\max(0, 0.8m - 1.6), 0.8m]\text{ s}$). On $\mathcal{D}_{\mathrm{fit}}$, we fit PCA subspaces and three causal Cholesky-RQS flows ($8$ spline bins, kernel-$3$ left-padded causal convolutions, timestamp-masked cross-attention $0 \le \tau_y(t) - \tau_x(j) \le 0.65\text{ s}$, $4$D geometric \textsc{AdaLN}): open visual (\texttt{VO}, $d{=}48$, $2.41\text{M}$ params), lip kinematics (\texttt{MF}, $d{=}48$, $2.85\text{M}$), and face-to-audio (\texttt{AF}, $d{=}36$, $2.07\text{M}$), totaling $7{,}331{,}230$ trainable parameters (down $42.04\%$ from $12{,}649{,}042$ in the $24$-flow architecture). All $20$ Schur subspace splines ($3.14\text{M}$ params) and the open-audio flow ($2.17\text{M}$) are eliminated: $\mathcal{F}_{\mathrm{cross}}$ scores \cref{eq:schur_res} with trace-scaled ridge $\lambda = \max(0.02\,\mathrm{tr}(\Sigma_{aa})/d_a, 10^{-5})$ via closed-form ridge-whitened log Mahalanobis energies, cosine errors, and equal-metric conditional-minus-marginal log-energy reductions, while \texttt{CStep\_av\_cos} fits a zero-parameter $12.5\text{ Hz}$ prefix-causal lip-audio ridge predictor ($d_{\mathrm{pca}}{=}96 \to 48$) using recursive running means $\mu_t = \frac{1}{t+1}\sum_{s=0}^t x_s$ on $3{,}965$ blacklist-verified $\mathcal{D}_{\mathrm{fit}}$ portraits (\cref{tab:channel_spec_app}, \cref{alg:mctf}).

\begin{figure}[!ht]
  \centering
  \centerline{\includegraphics[width=0.96\textwidth]{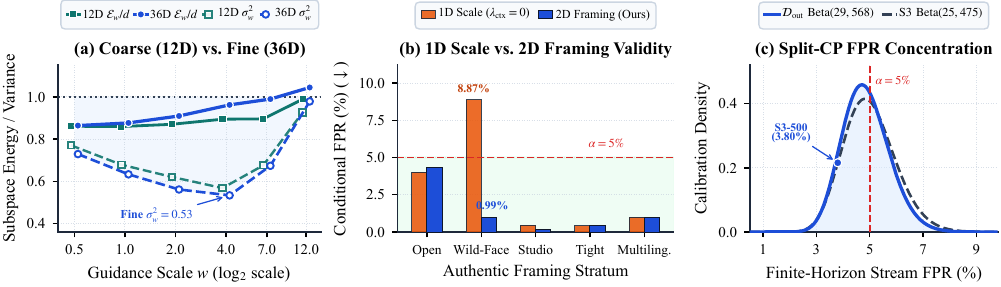}}
  \caption{\textbf{Subspace contraction, 2D framing validity, and split-conformal FPR concentration.} \textbf{(a)} Coarse pose ($12$D) vs.\ fine lip ($36$D) innovation energy and seed variance across \textsc{Ditto} guidance scales ($\sigma_w^2 = 0.53$ at $w{=}4.0$). \textbf{(b)} Conditional authentic FPR across the five framing strata, showing how 2D framing cuts Wild-Face FPR from $8.87\%$ ($\lambda_{\mathrm{ctx}}{=}0$) to $0.99\%$. \textbf{(c)} Theoretical calibration-conditional trajectory FPR densities $\mathrm{Beta}(29, 568)$ ($\mathcal{D}_{\mathrm{out}}$) and $\mathrm{Beta}(25, 475)$ (\textbf{S3-499}, observed \textbf{S3-500} streaming FPR $3.80\%$).}
  \label{fig:app_diag}
\end{figure}

\textbf{Localization and Gating Details.}
Signed lag statistics $D_k$ (\cref{eq:perm_dk}) use denominator $e + 10^{-8}$ ($e = \frac{1}{Td}\sum_{t=1}^T \|u_t\|^2$, $\hat{A}_k = \frac{1}{d(T-k)}\sum_{t=1}^{T-k} u_t^\top u_{t+k}$), and closed-form Schur energies take $\log(1 + \|r_\parallel\|_{\Sigma_\parallel^{-1}}^2 + d_\perp^2)$. Channel quantiles ($\mathcal{D}_{\mathrm{val}}$) and subgroup normal scores ($\mathcal{D}_{\mathrm{std}}$, across $J_O{=}3, J_F{=}2, J_T{=}2$ families of $13, 15, 8$ channels) use global ranks on $O$ and 1D log-face-area Gaussian kernel weights ($k{=}28$, $h_{\min}{=}0.35$) on $F, T$; branch $p$-values $(p_F, p_T)$ on $\mathcal{D}_{\mathrm{in}}$ ($798$ clips, $335$ face references) use source-prior-multiplied 2D kernel weights $\omega_i(c) = \tilde{\omega}_i K_h(c, c_i)$ on $c(x) = (\tilde{f}(x),\, \lambda_{\mathrm{ctx}} s_{\mathrm{ctx}}(x))$ ($\lambda_{\mathrm{ctx}}{=}1.0$, $d_{\mathrm{ctx}}{=}32$ static \textsc{DINOv2} Fisher projection; \cref{fig:app_diag}b). Positive-part Cauchy fusion clips $p$ at $10^{-5}$ ($H(p) = \cot(\pi\clip(p, 10^{-5}, 1/2))$), the motion-free geometric gate is $g(x) = \mathbb{I}_{\mathrm{face}}(x)\,\sigma(15(r_{\mathrm{det}}(x)-0.72))\,\sigma(80(\mathrm{FAR}(x)-0.032))$, and the streaming scene baseline is $\tau_{\mathrm{base}}(g_m) = (1 - g_m)\tau_{\mathrm{in,open}} + g_m\tau_{\mathrm{in,face}}$ from $\mathcal{D}_{\mathrm{in}}$ trajectory-max $95\%$ quantiles (with $\hat{\tau}_\alpha, \hat{\delta}_M = +\infty$ if $k^* > n_{\mathrm{out}}$ and $\hat{m} = +\infty$ if no prefix triggers).

\begin{table}[!ht]
  \caption{\textbf{Complete specification of all $30$ unique statistics ($36$ placements)} in \textsc{M-CTF} (\textsc{Pure-30}). $^\star$Denotes the $6$ cross-modal Schur statistics shared between global path $O$ and portrait path $F$; \textsc{Pure-29} drops only \texttt{CStep\_av\_cos}. Tail codes (\cref{eq:tail_shapes}): \texttt{1s} = upper, \texttt{2s} = two-sided.}
  \label{tab:channel_spec_app}
  \centering
  \footnotesize
  \setlength{\tabcolsep}{2.4pt}\coltabpad
  \begin{tabular}{@{}l c >{\raggedright\arraybackslash}p{1.75in} c >{\raggedright\arraybackslash}p{2.05in}@{}}
    \toprule
    Path / Subgroup (Count) & Source & Statistic Key(s) & Tail & Causal Prefix Definition \\
    \midrule
    Open $O$: Visual $V$ ($4$) & $\mathcal{F}_{\mathrm{cross}}$ & \texttt{G0\_v\_cls}, \texttt{G0\_v\_ctr}, \texttt{G0\_v\_cb}, \texttt{G0\_v\_ortho} & \texttt{1s} & Closed-form scene \texttt{[CLS]}, center, center--border, and orthogonal log Mahalanobis energies \\
    Open $O$: Acoustic $A$ ($3$) & $\mathcal{F}_{\mathrm{cross}}$ & \texttt{G0\_a\_cg}, \texttt{G0\_a\_wa}, \texttt{G0\_a\_wasd} & \texttt{1s} & Closed-form CLAP global and WavLM mean/SD log Mahalanobis energies \\
    Open $O$: Cross-Modal $S$ ($6$) & $\mathcal{F}_{\mathrm{cross}}$ & \texttt{G0\_s\_agv}$^\star$, \texttt{G0\_s\_vga}$^\star$, \texttt{G0\_s\_w4}$^\star$, \texttt{G0\_s\_pgd\_av}$^\star$, \texttt{G0\_s\_pgd\_va}$^\star$, \texttt{G0\_s\_pgd\_wav}$^\star$ & \texttt{1s} & Conditional CLAP${\mid}V$, scene${\mid}A$, $4$-window AV log energies and conditional-minus-marginal gaps \\
    \midrule
    Portrait $F$: Kinematic $M$ ($6$) & $\mathcal{F}_{\mathrm{cross}}$ & \texttt{G0\_m\_kin\_iso}, \texttt{G0\_m\_kin\_mcore}, \texttt{G0\_v\_kin\_iso}, \texttt{G0\_v\_kin\_mcore} & \texttt{2s} & Two-sided pose-canceled mouth and scene velocity/acceleration isotropic \& subspace log energies \\
    Portrait $F$: Kinematic $M$ & $\mathcal{F}_{\mathrm{cross}}$ & \texttt{G0\_m\_su}, \texttt{G0\_m\_gu} & \texttt{1s} & Mouth$-$upper difference and mouth${\mid}$upper Schur log energies \\
    Portrait $F$: Cross-Modal $S$ ($9$) & $\mathcal{F}_{\mathrm{cross}}$ & $6$ shared \texttt{G0\_s\_*}$^\star$ above $+$ \texttt{G0\_s\_cos\_cg}, \texttt{G0\_s\_cos\_all}, \texttt{G0\_s\_cos\_fc} & \texttt{1s} & Shared global cross-modal residuals plus bidirectional global/portrait ridge cosine errors \\
    \midrule
    Temporal $T$: Moments ($5$) & $\mathcal{F}_{\mathrm{innov}}$ & \texttt{MF\_D1}, \texttt{MF\_D2}, \texttt{MF\_vr3\_ratio\_all} & \texttt{1s} & Lip ($48$D) permutation-centered signed lags $D_1, D_2$ (\cref{eq:perm_dk}) and $3$-step $\log\mathrm{VR}_3$ \\
    Temporal $T$: Moments & $\mathcal{F}_{\mathrm{innov}}$ & \texttt{VO\_wh\_ar\_all}, \texttt{VO\_vr3\_ar\_all} & \texttt{2s} & Scene visual ($48$D) two-sided $1$-step $E_1$ and $3$-step $E_3$ WH innovation energies \\
    Temporal $T$: $12.5\text{ Hz}$ AV ($3$) & $\mathcal{F}_{\mathrm{innov}} / \text{Ridge}$ & \texttt{AF\_pcmi\_all}, \texttt{AF\_D1}, \texttt{CStep\_av\_cos} & \texttt{1s} & Face-to-audio ($36$D) predictive deficit and signed lag $D_1$, plus prefix-causal lip-audio ridge cosine error \\
    \bottomrule
  \end{tabular}
\end{table}

\begin{algorithm}[!ht]
  \caption{Causal \textsc{M-CTF} Five-Way Calibration and Prefix-Consistent Inference}
  \label{alg:mctf}
  \small
  \begin{algorithmic}[1]
    \STATE {\bfseries Stage I (Real-Only Calibration):} Parent-disjoint splits $\mathcal{D}_{\mathrm{fit}}, \mathcal{D}_{\mathrm{val}}, \mathcal{D}_{\mathrm{std}}, \mathcal{D}_{\mathrm{in}}, \mathcal{D}_{\mathrm{out}}$, level $\alpha \in (0,1)$
    \STATE Fit PCA subspaces, $3$ causal flows (\texttt{VO}, \texttt{MF}, \texttt{AF}), and closed-form Schur ridge operators on $\mathcal{D}_{\mathrm{fit}}$
    \STATE Fit normal-quantile tail scalers $v_{b,q}$ on $\mathcal{D}_{\mathrm{val}}$, subgroup calibrators $z_{b,j}$ on $\mathcal{D}_{\mathrm{std}}$, and inner pools $(S_O, S_F, S_T, \tau_{\mathrm{base}})$ on $\mathcal{D}_{\mathrm{in}}$
    \STATE On $\mathcal{D}_{\mathrm{out}}$ ($n_{\mathrm{out}}$ streams), set $k^* \leftarrow \lceil(1-\alpha)(n_{\mathrm{out}}+1)\rceil$, offline cutoff $\hat{\tau}_\alpha \leftarrow S_{M,(k^*)}$, and streaming excess cutoff $\hat{\delta}_M \leftarrow E_{(k^*)}$
    \STATE {\bfseries Stage II (Causal Inference):} Incoming audio-visual chunks $X_{1:m_{\mathrm{last}}}$ ($0.8\text{ s}$ step, $m_{\mathrm{last}} \le M$)
    \FOR{causal checkpoint $m = 1, \dots, m_{\mathrm{last}}$}
      \STATE Extract causal \textsc{DINOv2}, \textsc{WavLM}, and \textsc{CLAP} prefix states; update 2D framing $c_m$ and geometric gate $g_m$
      \STATE Compute flow innovations $u_{1:T(m)}$ and closed-form Schur residuals $r_m$; pool path scores $(S_{O,m}, S_{F,m}, S_{T,m})$ (\cref{eq:lse_regime})
      \STATE Evaluate global $p_{O,m}$ and 2D-localized $(p_{F,m}, p_{T,m})$ on $\mathcal{D}_{\mathrm{in}}$ (\cref{eq:p_loc}), and fuse $S_m$ via positive-part Cauchy (\cref{eq:unified_score})
      \IF{streaming mode \textbf{and} $S_m > \tau_{\mathrm{base}}(g_m) + \hat{\delta}_M$}
        \STATE \textbf{return} $(\text{Reject } H_0,\, \hat{m} = m,\, S_m)$
      \ENDIF
    \ENDFOR
    \STATE \textbf{if} streaming mode \textbf{then return} $(\text{No alarm},\, \hat{m} = +\infty,\, S_{m_{\mathrm{last}}})$ \textbf{else return} $(\mathbb{I}\{S_M > \hat{\tau}_\alpha\},\, S_M)$
  \end{algorithmic}
\end{algorithm}

\subsection{Media Prefix Causality, Frame-Rate Controls, and Architecture Ablations}

\textbf{Zero-Lookahead Media Causality and Frame-Rate Operator Controls.}
To verify end-to-end prefix causality from raw containers (\texttt{RGB+PCM}), we overwrote the entire future media suffix after $t_{\mathrm{cut}} \in \{0.8, 1.6, 2.4, 3.2\}\text{ s}$ across $16$ evaluation clips and re-ran decoding, stabilization, landmark tracking, feature extraction, and scoring: the maximum absolute difference across all $30$ statistics, covariates $(g_m, c_m)$, branch ranks, and fused scores $S_m$ is identically $0.0$, with zero alarm flips under both \textbf{Excess Order} and \textbf{Global Order}. Furthermore, applying symmetric $25 \to 12.5\text{ Hz}$ temporal operators equally to authentic and synthetic videos ($30$ paired \textsc{StableAvatar} and $30$ \textsc{THB} sources) confirms that $(D_1, D_2)$ reflects genuine trajectory dynamics rather than downsampling artifacts: $2$-frame causal averaging yields $65.22\%$ $4$-stat lip AUROC ($64.89\%$ full \textsc{M-CTF}), stride-$2$ even/odd frame decimation yields $64.67\%$ / $63.56\%$, and $3$-tap binomial smoothing yields $65.78\%$.

\textbf{Ablation Controls and Computational Cost (\cref{tab:ablation_full_app}).}
Across matched $\mathcal{D}_{\mathrm{out}}$ calibration, removing \texttt{CStep\_av\_cos} (\textsc{Pure-29}) leaves four-suite performance virtually unchanged ($76.48\%$ \textbf{Avg.-4}, $39.50\%$ \textbf{4-E@5}) while slightly raising \textsc{StableAvatar} AUROC ($67.80\%$). Alternative three-path combiners (\texttt{LogP}, \texttt{EqualMean-Z}, \texttt{Compact-19}) maintain $75.67\text{--}77.21\%$ \textbf{Avg.-4}, whereas hard maximum pooling (\texttt{Max-Z}) drops \textbf{4-E@5} to $27.75\%$ and fixed mixing ($g \equiv 0.5$) inflates development worst-source FPR to $8.50\%$. On one NVIDIA RTX PRO 6000 Blackwell GPU ($3.54\text{ GiB}$ peak VRAM), full end-to-end decoding, backbone extraction, and scoring of a $4.0\text{ s}$ clip takes $1{,}947.4\text{ ms}$ median at batch $1$ ($2.05\times$ real time; $1{,}837.2\text{ ms}$ decode+backbones, $107.3\text{ ms}$ detector head vs.\ $139.0\text{ ms}$ for the $24$-flow head) and $390.4\text{ ms/clip}$ at batch $16$ ($10.25\times$ real time, $2.56\text{ clips/s}$).

\begin{table}[!ht]
  \caption{\textbf{Architecture, pooling, and split sensitivity under shared five-way disjoint calibration} ($\alpha{=}0.05$): four-suite AUROC and \textbf{4-E@5}, $540$-source \textsc{StableAvatar} ($w{=}2$) AUROC and \textbf{E@5}, six-suite max FPR (\textbf{Mx6}), wild-face FPR (\textbf{Wild}), $5$-stratum max framing FPR (\textbf{Grp5}), unseen \textsc{VoxCeleb2} FPR (\textbf{Vox2}), and independent \textbf{S3-500} recalibrated offline FPR (\%).}
  \label{tab:ablation_full_app}
  \centering
  \footnotesize
  \setlength{\tabcolsep}{2.5pt}\coltabpad
  \begin{tabular}{l cc cc ccccc}
    \toprule
    \multirow{2}{*}{Model / Control Variant} & \multicolumn{2}{c}{Four Suites ($\uparrow$)} & \multicolumn{2}{c}{StabAv.\ $w{=}2$ ($\uparrow$)} & \multicolumn{5}{c}{Authentic FPR ($\downarrow$)} \\
    \cmidrule(lr){2-3}\cmidrule(lr){4-5}\cmidrule(lr){6-10}
    & Avg.-4 & 4-E@5 & AUROC & E@5 & Mx6 & Wild & Grp5 & Vox2 & S3-500 \\
    \midrule
    24-Flow Spline Schur (v4, same $798/596$ budget) & $75.16$ & $28.25$ & $59.38$ & $9.26$ & $6.33$ & $0.49$ & $3.59$ & $1.20$ & $5.00$ \\
    Spatial Specialist ($O + F$, single-branch) & $75.94$ & $36.33$ & $52.75$ & $5.28$ & $5.00$ & $3.45$ & $4.30$ & $3.20$ & $6.20$ \\
    Temporal Specialist ($T$, single-branch) & $65.03$ & $22.58$ & $\mathbf{74.53}$ & $\mathbf{20.37}$ & $3.67$ & $2.46$ & $4.16$ & $1.80$ & $5.40$ \\
    \midrule
    Open Only ($g \equiv 0$, global Schur $O$) & $74.98$ & $39.00$ & $49.86$ & $4.91$ & $0.67$ & $0.49$ & $4.45$ & $0.40$ & $4.00$ \\
    Fixed Gate Mix ($g \equiv 0.5$, Dev max FPR $8.50\%$) & $\mathbf{80.10}$ & $\mathbf{45.08}$ & $66.31$ & $12.13$ & $2.67$ & $\mathbf{0.00}$ & $6.17$ & $0.40$ & $5.00$ \\
    1D Face Scale Only ($\lambda_{\mathrm{ctx}} = 0$) & $77.69$ & $37.33$ & $67.21$ & $14.17$ & $3.33$ & $8.87$ & $8.87$ & $1.20$ & $6.40$ \\
    \midrule
    Three-Path EqualMean-Z Combiner & $77.21$ & $42.50$ & $67.28$ & $10.56$ & $0.67$ & $\mathbf{0.00}$ & $4.45$ & $\mathbf{0.00}$ & $4.20$ \\
    Three-Path Max-Z Combiner & $72.64$ & $27.75$ & $66.19$ & $11.30$ & $2.00$ & $2.46$ & $\mathbf{3.01}$ & $1.80$ & $4.80$ \\
    Three-Path Fisher $-\log p$ Combiner & $77.12$ & $41.08$ & $67.46$ & $11.76$ & $0.67$ & $\mathbf{0.00}$ & $4.45$ & $0.40$ & $4.40$ \\
    Compact-19 ($19$ unique stats, $-\log p$) & $75.67$ & $43.17$ & $70.73$ & $13.98$ & $\mathbf{0.33}$ & $\mathbf{0.00}$ & $4.45$ & $0.20$ & $4.40$ \\
    Pure-29 ($-$CStep, $29$ unique stats, Cauchy) & $76.48$ & $39.50$ & $67.80$ & $16.76$ & $1.33$ & $1.97$ & $4.30$ & $0.80$ & $5.20$ \\
    Alternate $60/40$ Split Seed (\textsc{Pure-30}) & $75.35$ & $37.25$ & $67.24$ & $15.19$ & $3.33$ & $4.43$ & $4.43$ & $1.40$ & $4.40$ \\
    \rowcolor{oursrow}\textbf{M-CTF (Pure-30, Primary Locked)} & $76.36$ & $38.92$ & $66.46$ & $12.59$ & $2.00$ & $0.99$ & $4.30$ & $1.00$ & $5.00$ \\
    \bottomrule
  \end{tabular}
\end{table}

\FloatBarrier
\section{Temporal Mechanism Diagnostics, Reference Weighting, and Streaming Breakdown}
\label{app:mech}

\subsection{Fixed-Head Portmanteau Contrasts, Guidance Intervention, and Local Reference Weight}

\textbf{Signed Lag Centering vs.\ Portmanteau White-Noise Tests (\cref{tab:mech_stream_app}a).}
On the frozen $d{=}48$ lip flow evaluated across all $540$ \textsc{StableAvatar} ($w{=}2$, $1{,}080$ synthetic clips) sources, $(D_1, D_2)$ ($67.97\%$ AUROC, $13.06\%$ \textbf{E@5}) outperforms upper-tail \textsc{Ljung--Box}($2$) by $+25.28$ points ($[+20.93, +29.60]$), two-sided folded \textsc{Ljung--Box}($2$) by $+18.53$ points ($[+15.00, +22.02]$), two-sided \textsc{Box--Pierce}($2$) by $+18.38$ points, permutation-centered quadratic trace by $+20.94$ points, unnormalized $4$-moment $M_4$ by $+6.02$ points ($[+4.23, +7.78]$), and $D_1$ alone by $+3.88$ points ($[+2.36, +5.37]$), while also improving over uncentered $(\hat{A}_1, \hat{A}_2)$ ($+0.65$ points, $[+0.26, +1.02]$). For \texttt{CStep\_av\_cos}, strict prefix-causal running-mean centering reaches $65.85\%$ AUROC (within $1.38$ points of whole-$4\text{ s}$ offline centering at $67.23\%$, and $+9.78$ points above fixed-mean velocity centering).

\textbf{Controlled Guidance Intervention and Local Reference Resolution.}
Holding speaker identity and initial diffusion noise fixed across $60$ paired \textsc{StableAvatar} sources while lowering audio guidance from $w{=}5$ to $w{=}2$ halves normalized squared drift ($0.0875 \to 0.0450$) at nearly constant seed variance ($0.9185 \to 0.9231$) and raises \textsc{M-CTF} AUROC from $63.92\%$ to $71.50\%$ ($+7.58$ points, $95\%$ CI $[+3.64, +11.71]$; $+5.15$ points $[+1.96, +8.46]$ on the temporal specialist). Under the frozen $\mathcal{D}_{\mathrm{out}}$ threshold ($4.4466$), finite portrait local kernel weight on $\mathcal{D}_{\mathrm{in}}$ (median $W_T = 27.18$, minimum local $p_T \approx 0.0355$) caps isolated temporal Cauchy contributions below $\hat{\tau}_{0.05}$, yielding $0.93\%$ ($10/1{,}080$) frozen recall at $0.56\%$ FPR on \textsc{StableAvatar}, whereas in-domain portrait outer calibration on $599$ disjoint \textsc{First Impressions} sources (\textbf{FI-599}) lifts \textsc{M-CTF} recall to $13.24\%$ at $5.56\%$ FPR ($19.17\%$ at $6.85\%$ FPR under \textbf{S3-499} outer calibration). Counterfactually scaling portrait reference counts to $1{,}652$ historic portraits reduces unreachable \textsc{StableAvatar} clips from $1{,}030/1{,}080$ to $0$, yet simultaneously raises $\hat{\tau}_{0.05}$ from $4.447$ to $6.926$ ($21/1{,}080$ frozen hits, \textbf{4-E@5} $35.67\%$), confirming that domain-conditioned outer thresholds rather than unweighted pool growth govern cross-domain operating recall.

\subsection{Complete Multi-Source Causal Streaming Breakdown}
\label{app:streaming}

\begin{figure}[!ht]
  \centering
  \centerline{\includegraphics[width=0.90\textwidth]{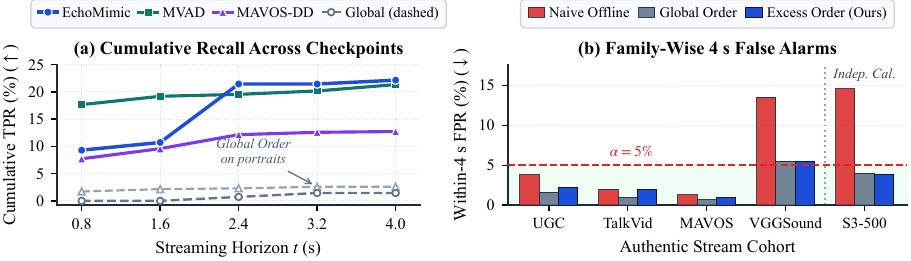}}
  \caption{\textbf{Finite-horizon causal streaming across checkpoints and cohorts.} \textbf{(a)} Cumulative within-$t$ recall ($0.8\text{--}4.0\text{ s}$) for \textbf{Excess Order} (solid) vs.\ \textbf{Global Order} (dashed), lifting portrait recall on \textsc{EchoMimic} and \textsc{MAVOS-DD}. \textbf{(b)} Family-wise within-$4\text{ s}$ authentic FPR across multi-source cohorts and $500$ independent outer-calibrated streams (\textbf{S3-500}): naive repeated thresholding inflates FPR nearly threefold, whereas \textbf{Excess Order} holds \textbf{S3-500} to $3.80\%$.}
  \label{fig:stream_scale}
\end{figure}

\cref{fig:stream_scale} and \cref{tab:mech_stream_app}b detail checkpoint-wise cumulative detection recall ($0.8\text{--}4.0\text{ s}$) and within-$4.0\text{ s}$ authentic false-alarm rates across all five multi-source streaming cohorts ($1{,}524$ authentic streams; $535/596$ $\mathcal{D}_{\mathrm{out}}$ streams reach all five checkpoints, with shorter streams maximizing over available prefixes), \textbf{S3-500} subcohorts, and \textsc{Pure-29} ($-$CStep). \textbf{Excess Order} holds \textbf{S3-500} family-wise FPR to $3.80\%$ ($19/500$: $6/183$ \textsc{OHV-sh0}, $0/65$ \textsc{OHV-sh5}, $2/44$ \textsc{Vox2-rem}, $6/137$ \textsc{Vox2-fresh}, $5/71$ \textsc{FI-rem}) and lifts within-$4\text{ s}$ recall over \textbf{Global Order} from $1.43\%$ to $22.14\%$ on \textsc{EchoMimic}, $2.57\%$ to $12.71\%$ on \textsc{MAVOS-DD}, and $0.00\%$ to $6.25\%$ on low-guidance \textsc{Ditto-Low} ($8.33\%$ in \textsc{Pure-29} at $4.60\%$ \textbf{S3-500} FPR).

\begin{table}[!ht]
  \caption{\textbf{Fixed-head temporal mechanism progression and complete finite-horizon streaming breakdown.} \textbf{(a)} Same-head ($d{=}48$ lip flow, 2D-localized) comparison against portmanteau tests and \texttt{CStep} centering modes on $540$-source \textsc{StableAvatar} ($w{=}2$), multi-seed \textsc{Ditto} mean, and \textsc{THB}. \textbf{(b)} Complete $5$-step ($0.8\text{--}4.0\text{ s}$, $\alpha{=}0.05$) streaming authentic FPR and synthetic TPR / median delay (s) for \textsc{M-CTF} (\textsc{Pure-30}) and \textsc{Pure-29} ($-$CStep).}
  \label{tab:mech_stream_app}
  \centering
  \footnotesize
  \textbf{(a) Fixed Lip-Flow Temporal Statistics, Portmanteau Baselines, and Stepwise AV Centering Modes (\%)}\\[2pt]
  \setlength{\tabcolsep}{2.0pt}\coltabpad
  \begin{tabular}{@{}l ccc cc@{}}
    \toprule
    Statistic / Operator & StabAv.\ $w{=}2$ AUROC $[95\%\text{ CI}]$ & E@5 & $\mathrm{mTPR}_{0:5}$ & Ditto Mean & THB-600 \\
    \midrule
    Two-sided folded full lip NLL & $46.06\;[43.15, 48.98]$ & $2.96$ & $1.31$ & $78.42$ & $58.99$ \\
    Two-sided $1$-step energy ($E_1$) & $48.03\;[45.14, 50.93]$ & $2.69$ & $1.10$ & $66.90$ & $60.80$ \\
    $+$\,Unnormalized lag-$1$ ($E_1, L_1$) & $59.62\;[57.02, 62.21]$ & $6.57$ & $3.47$ & $\mathbf{74.57}$ & $45.08$ \\
    $+$\,$3$-step moments ($E_1, L_1, E_3, \log\mathrm{VR}_3$) & $61.95\;[59.40, 64.48]$ & $6.48$ & $3.70$ & $73.76$ & $43.49$ \\
    \midrule
    \textsc{Ljung--Box}($2$), upper $1$-sided \cite{ljung1978measure} & $42.69\;[39.89, 45.58]$ & $2.04$ & $0.88$ & $55.96$ & $59.60$ \\
    \textsc{Ljung--Box}($2$), $2$-sided folded & $49.44\;[46.46, 52.45]$ & $5.19$ & $2.54$ & $41.03$ & $54.44$ \\
    \textsc{Box--Pierce}($2$), $2$-sided folded & $49.59\;[46.62, 52.59]$ & $5.28$ & $2.54$ & $41.00$ & $54.52$ \\
    Perm.-centered quadratic trace ($2$-sided) & $47.03\;[44.12, 49.96]$ & $3.89$ & $1.48$ & $44.62$ & $55.10$ \\
    Uncentered signed lags $(\hat{A}_1, \hat{A}_2)$ & $67.32\;[65.10, 69.57]$ & $\mathbf{13.33}$ & $7.42$ & $66.23$ & $31.05$ \\
    Perm.-centered signed lag-$1$ ($D_1$) & $64.09\;[61.68, 66.47]$ & $12.50$ & $6.65$ & $69.70$ & $31.57$ \\
    \rowcolor{oursrow}\textbf{Perm.-centered signed $(D_1, D_2)$} & $\mathbf{67.97}\;[65.74, 70.20]$ & $\underline{13.06}$ & $\mathbf{8.21}$ & $64.73$ & $31.89$ \\
    \midrule
    \texttt{CStep} ($12.5\text{ Hz}$ ridge, fixed-mean) & $56.07\;[54.62, 57.64]$ & $5.74$ & $3.18$ & $61.20$ & $\mathbf{61.53}$ \\
    \texttt{CStep} ($12.5\text{ Hz}$ ridge, prefix-causal) & $65.85\;[63.09, 68.63]$ & $6.39$ & $2.90$ & $54.46$ & $55.24$ \\
    \texttt{CStep} ($12.5\text{ Hz}$ ridge, offline $4\text{ s}$) & $67.23\;[64.43, 69.99]$ & $7.31$ & $3.36$ & $51.94$ & $53.71$ \\
    \bottomrule
  \end{tabular}\\[5pt]
  \textbf{(b) Complete Within-$4.0\text{ s}$ Causal Streaming Breakdown ($\alpha{=}0.05$; TPR / Median Delay in s)}\\[2pt]
  \setlength{\tabcolsep}{1.45pt}\coltabpad
  \begin{tabular}{l cccccc @{\hspace{4pt}} cccc}
    \toprule
    \multirow{2}{*}{Model \& Rule} & \multicolumn{6}{c}{Within-$4\text{ s}$ Authentic FPR (\%) ($\downarrow$)} & \multicolumn{4}{c}{Within-$4\text{ s}$ TPR (\%) / Med.\ Delay (s)} \\
    \cmidrule(lr){2-7}\cmidrule(lr){8-11}
    & UGC & TalkVid & MAVOS & VGG & Ditto-R & \textbf{S3-500} & MVAD & MAVOS-DD & EchoMimic & Ditto-Low \\
    \midrule
    Pure-30: \textit{Naive} & $3.80$ & $2.00$ & $1.33$ & $13.50$ & $0.00$ & $14.60$ & $34.05 / 0.8$ & $14.86 / 0.8$ & $27.14 / 2.4$ & $10.42 / 3.2$ \\
    Pure-30: \textbf{Global} & $\mathbf{1.60}$ & $\mathbf{1.00}$ & $\mathbf{0.67}$ & $\mathbf{5.50}$ & $\mathbf{0.00}$ & $4.00$ & $\mathbf{22.13} / 0.8$ & $2.57 / 0.8$ & $1.43 / 2.8$ & $0.00 / \text{--}$ \\
    \rowcolor{oursrow}\textbf{Pure-30: Excess} & $2.20$ & $2.00$ & $1.00$ & $\mathbf{5.50}$ & $\mathbf{0.00}$ & $\mathbf{3.80}$ & $21.33 / 0.8$ & $12.71 / 0.8$ & $22.14 / 2.4$ & $6.25 / 1.6$ \\
    \midrule
    Pure-29: \textbf{Global} & $\mathbf{1.60}$ & $\mathbf{1.00}$ & $\mathbf{0.67}$ & $\mathbf{5.50}$ & $\mathbf{0.00}$ & $5.20$ & $\mathbf{22.13} / 0.8$ & $2.71 / 0.8$ & $2.14 / 2.4$ & $0.00 / \text{--}$ \\
    Pure-29: \textbf{Excess} & $2.20$ & $2.00$ & $1.00$ & $\mathbf{5.50}$ & $\mathbf{0.00}$ & $4.60$ & $21.24 / 0.8$ & $\mathbf{13.29} / 0.8$ & $\mathbf{24.29} / 1.6$ & $\mathbf{8.33} / 3.2$ \\
    \bottomrule
  \end{tabular}
\end{table}

\end{document}